\documentclass{article}
\PassOptionsToPackage{preprint}{icml2027}
\usepackage[T1]{fontenc}
\usepackage{microtype}
\usepackage{graphicx}
\usepackage{booktabs}
\usepackage{multirow}
\usepackage[table]{xcolor}
\usepackage{tabularx}
\usepackage[hyperfootnotes=false]{hyperref}
\usepackage{xurl}

\usepackage{icml2027}
\usepackage{amsmath,amssymb}
\usepackage{amsthm}
\newtheorem{theorem}{Theorem}[section]
\newtheorem{proposition}[theorem]{Proposition}

\definecolor{LoopResResult}{HTML}{DDEBF7}
\newcolumntype{Y}{>{\centering\arraybackslash}X}
\newcommand{\model}{LoopRes}
\newcommand{\method}{ReDAPT}
\newcommand{\methodfull}{Recurrent Depth Adaptation for Large Reasoning Models}
\icmltitlerunning{\method{}: Recurrent Depth Adaptation}
\newcommand{\nr}{\mathrm{N}}
\newcommand{\lr}{\mathrm{R}}

\makeatletter
\renewcommand{\ICML@preprint}{\textit{Preprint.}}
\makeatother
\hypersetup{pdfsubject={Preprint}}

\newcommand{\paperauthors}{%
  \begin{icmlauthorlist}
    \icmlauthor{Yecheng Wu}{mit}
    \icmlauthor{Song Han}{mit,nvidia}
    \icmlauthor{Han Cai}{nvidia}
  \end{icmlauthorlist}
  \icmlaffiliation{mit}{Massachusetts Institute of Technology}
  \icmlaffiliation{nvidia}{NVIDIA}
  \icmlcorrespondingauthor{Yecheng Wu}{wyc557@mit.edu}%
}
\newcommand{\abstractcode}{\space Code is released at {\urlstyle{same}\url{https://github.com/jet-ai-projects/ReDAPT}}.}
\newcommand{\paperstatements}{}

\begin{document}
\twocolumn[
  \icmltitle{\method{}: \methodfull{}}
  \paperauthors
  \icmlkeywords{Recurrent transformers, on-policy distillation, reasoning models}
  \vskip 0.3in
]
\printAffiliationsAndNotice{}

\begin{abstract}
Looped Transformers give each token more computation by applying the
same layers repeatedly. Existing approaches typically train looped models
from scratch or adapt pretrained base models to use loops. We introduce
\method{}, a two-stage pipeline that converts fully post-trained
non-recurrent Transformers into looped models with three passes through
their middle layers. Supervised fine-tuning (SFT) first adapts the
model to recurrence. On-policy distillation (OPD) then uses feedback
on the model's own responses to help it reason more effectively
with the added depth. We apply \method{} to six models across
the Qwen3, OLMo 3, and Ministral 3 families, ranging from a 1.7B
dense model to a 30B mixture-of-experts model.
The average gains over the starting models are 13.4 percentage
points on competition math and 19.3 points on code generation
for all six models, and 17.1 points on multi-turn tool use
for the four Qwen3 models. With the same training recipe, the
looped models also outperform their non-recurrent counterparts
in all three domains.
We find that (1) SFT teaches the model to use recurrent
depth, (2) recurrence shifts OPD gains toward harder math
problems, and (3) the same OPD update improves accuracy more
in the later passes than in the first. Together, our experiments
establish \method{} as an effective route for
converting existing reasoning models into stronger looped models.\abstractcode
\end{abstract}

\section{Introduction}
\label{sec:intro}

Reasoning LLMs can solve difficult problems by writing out
intermediate steps in a chain of thought~\citep{yang2025qwen3,wei2022chain}.
Recent work on looped Transformers explores whether models can
also reason step by step in their hidden
states~\citep{geiping2025scaling,wang2026loopopd,saunshi2025latent}.
Before predicting each token, a looped Transformer makes several
passes through a shared block of layers~\citep{dehghani2019universal}.
Each pass can refine the representation produced by the previous one.

Language models can learn to use these repeated passes during
pretraining~\citep{geiping2025scaling,zhu2025ouro}. Loops can also be
introduced later, when a pretrained base model undergoes
supervised fine-tuning (SFT) on reasoning
traces~\citep{zhao2026loopres,sukthanker2026freeloop}.
Even then, the model learns to use loops as it learns to
generate chains of thought. Neither approach draws on the
strengths of a fully post-trained LLM, which already excels
at challenging reasoning tasks without loops~\citep{yang2025qwen3}.
This motivates our central question:
\emph{How can we use post-training to turn such a model into a
looped model while further improving its reasoning ability?}

\begin{figure*}[t]
\centering
\includegraphics[width=\textwidth]{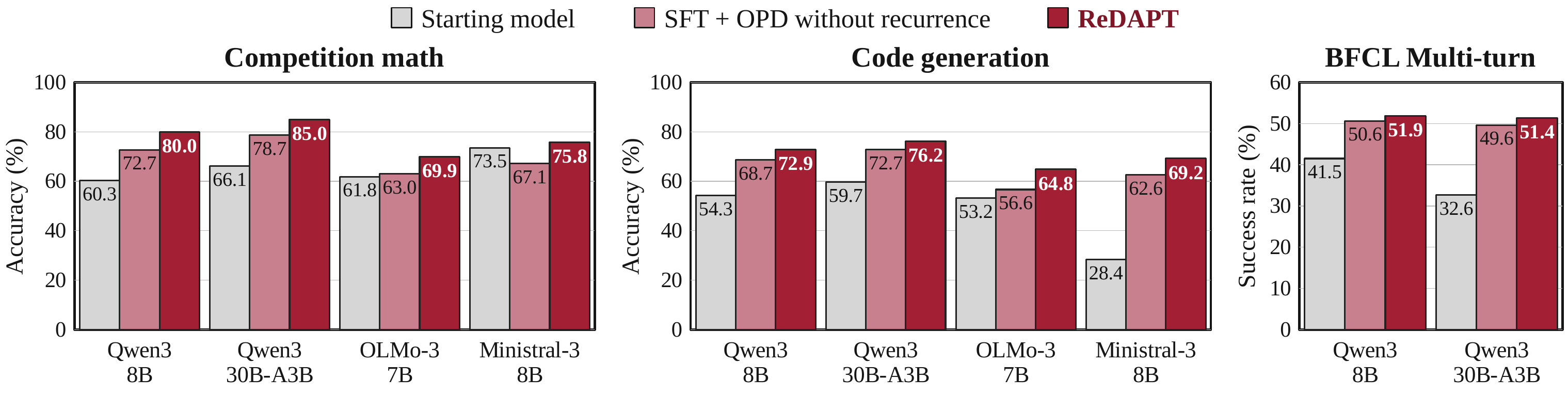}
\caption{\textbf{\method{} improves performance on math, code, and multi-turn tool use.}
By adapting models to recurrence with SFT and then refining their reasoning
with OPD, \method{} outperforms both the starting models and their
non-recurrent counterparts trained with the same recipe.
Full results are reported in Tab.~\ref{tab:main}.}
\label{fig:main}
\end{figure*}

Since the starting model can already generate high-quality
solutions, we first test whether it can learn to use the extra
depth through on-policy distillation (OPD). In OPD, a teacher
provides token-level feedback on the model's own
responses~\citep{agarwal2024policy,gu2024minillm}.
We compare Qwen3-4B with a looped variant that uses
\model{}~\citep{zhao2026loopres}. On HMMT25, OPD alone yields
51.35\% accuracy for the original model but completely fails for the
looped model.
This contrast suggests that even a strong reasoning model
cannot learn to use the extra passes through OPD alone.
After SFT, however, OPD raises the looped model's accuracy
to 62.81\%, well above the 54.69\% achieved by the
non-recurrent model trained with the same recipe.

These results motivate \method{}, a two-stage pipeline that
combines SFT and OPD for recurrent depth adaptation.
During SFT, the model learns to use recurrent depth by imitating
expert demonstrations. During OPD, it learns from teacher feedback
on the solutions it generates with the loop.
On AIME 2026, our looped Qwen3-8B achieves 86.35\% accuracy,
greatly improving upon both the 68.44\% accuracy of our
non-recurrent starting model and the 75.42\% it reaches
with OPD alone. This result also surpasses the looped
model's 79.38\% with SFT alone and the original model's
80.52\% with the full recipe, suggesting that recurrence and
two-stage post-training are complementary. To understand why,
we analyze how recurrence interacts with SFT and OPD. We
highlight three main findings.

\noindent\textbf{SFT teaches the model to use recurrent depth.}
After we convert the model to a looped architecture, OPD alone
cannot teach it to use the extra passes, while SFT is necessary
to drive this adaptation.
We observe that SFT strengthens activations in later passes
relative to the first, while OPD preserves this pattern.
This may explain why SFT helps models adapt to recurrent reasoning.

\noindent\textbf{Recurrence shifts OPD gains toward harder problems.}
Compared with non-recurrent models, looped models gain more
from OPD on hard problems. Recurrent depth increases the
student's capacity to learn from the teacher, while OPD
helps the student use that depth effectively.

\noindent\textbf{The same OPD update helps more in later passes.}
We find that the OPD update to the shared layers has little
effect in the first pass but yields substantial gains in both
later passes, especially the second. We hypothesize that OPD
helps the model solve hard problems by refining the reasoning
strategy it develops in the first pass.

We conduct extensive experiments to evaluate the generality of our
method. We apply this two-stage pipeline to six post-trained models
from the Qwen3, OLMo 3, and Ministral 3 families~\citep{yang2025qwen3,olmo2026olmo3,liu2026ministral3}, covering dense and
mixture-of-experts architectures. Our training and evaluation span
competition math, code generation, and multi-turn tool use.
Figure~\ref{fig:main} compares four models. Across all six starting models,
\method{} gains an average of
13.4 points on competition math and 19.3 points on
code generation. The four converted Qwen3 models gain 17.1 points on
BFCL multi-turn tasks~\citep{pmlr-v267-patil25a}. Notably, conversion raises
Qwen3-30B-A3B's mean math accuracy from 66.11\% to 85.00\% and
Ministral-3-8B-Reasoning's LiveCodeBench v6 accuracy from 29.58\% to 66.41\%.
The looped Qwen3 models also greatly outperform non-recurrent counterparts
trained with the same post-training recipe across all domains.
These results demonstrate \method{} as an effective way to turn existing
reasoning models into stronger looped models.

\begin{figure*}[t]
\centering
\includegraphics[width=\textwidth]{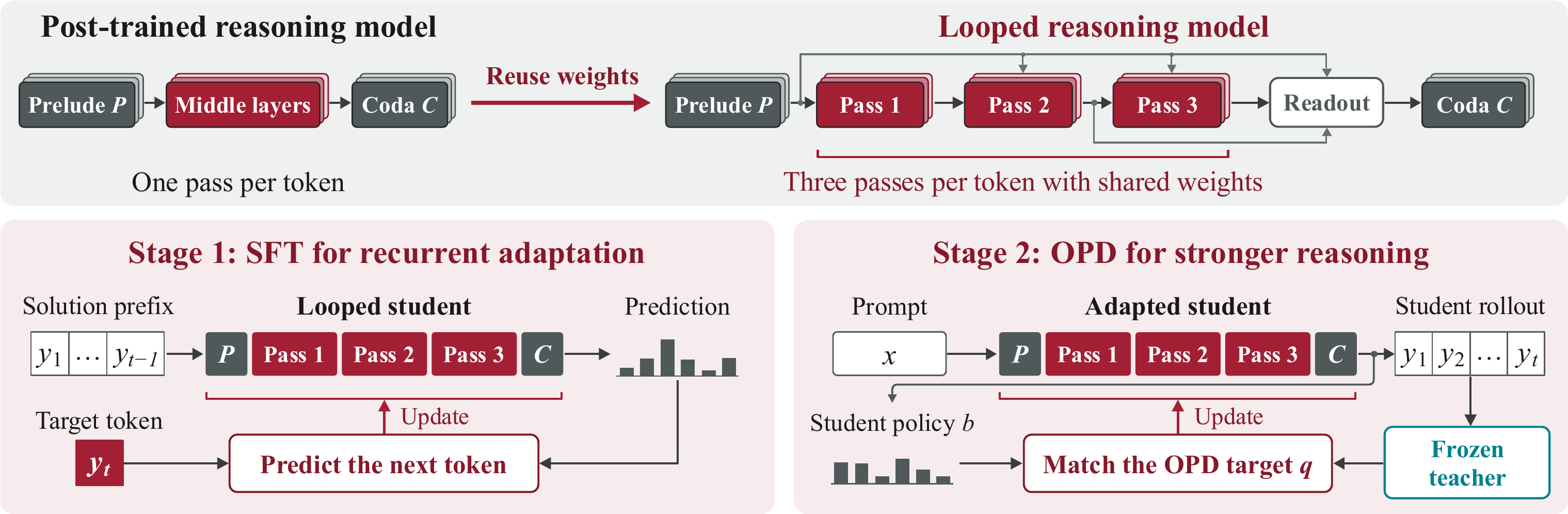}
\caption{\textbf{Overview of \method{}.}
We first convert a post-trained reasoning model into a looped student by running
its middle layers three times per token with shared weights. \textbf{Stage~1~(SFT):} The student learns to use all three passes to predict the next token $y_t$
from the prefix. \textbf{Stage~2~(OPD).}
The adapted student generates a response to prompt $x$. At each step,
we use log-probability differences between two frozen teacher anchors
to reweight the student's distribution $b$. We then train the student to
match the resulting target $q$.}
\label{fig:pipeline}
\end{figure*}

\section{Related Work}
\label{sec:related}

\paragraph{Looped Transformers.}
Sharing layers across depth enables iterative computation in
Transformers~\citep{dehghani2019universal,dabre2019stacking,giannou2023programmable,yang2024learning,saunshi2025latent,kohli2026loopthink}.
Recent work trains language models with depth recurrence during
pretraining~\citep{geiping2025scaling,alabdulmohsin2025rins,zhu2025ouro,prairie2026parcae,gao2026loopies},
allocates recurrent depth adaptively~\citep{bae2025mor,jeddi2026loopformer,fu2026thinkathard,wei2026directmixtureoptimizationlooped},
and studies or improves computation within individual
passes~\citep{yang2026stars,williams2026process,kaissis2026attribution,yu-etal-2026-loopcd,chen2026learningrecurrenceinternalizingdepthinduced}.
Another line adds loops to pretrained
models~\citep{bae2025relaxed,park2026loopus,chen2026uploop,zeng2026scalingloop,sukthanker2026freeloop,COLM2026_50ee6db5,xie2026posttrainingloopsworkhybrid}.
\method{} adopts \model{}~\citep{zhao2026loopres} as its loop architecture
and adapts fully post-trained reasoning models to benefit from the added depth.

\paragraph{On-Policy Distillation.}
OPD builds on knowledge distillation~\citep{hinton2015distilling,kim2016sequence}
and imitation learning~\citep{ross2011dagger,lin2020imitkd}
by supervising student-generated rollouts~\citep{gu2024minillm,agarwal2024policy}.
Recent work improves distillation objectives~\citep{ko2024distillm,jin2026entropy},
studies when teacher feedback helps~\citep{fu2026revisiting,li2026rethinking,wang2026teachability},
and caches supervision for offline updates~\citep{wu2026lightning,wu2026lightning2,sun2026distributional}.
Multi-teacher methods combine specialists~\citep{ma2026mopd,chen2026capability}.
Self-distillation constructs teachers using privileged
information~\citep{zhao2026opsd,shenfeld2026continual,hubotter2026sdpo,penaloza2026privileged}
or a weakened copy~\citep{wu2026wisd}. Direct On-Policy Distillation (DOPD) and related weak-to-strong methods
use differences in token log probabilities between paired models as
supervision~\citep{feng2026direct,yu2026weakstrong,gu2026compass}.
For looped models, prior work applies OPD during
conversion~\citep{huang2026bridging} or distills the final pass into an
earlier one~\citep{wang2026loopopd}.
\method{} uses Lightning Weave's offline DOPD with the tilted-target
objective~\citep{wu2026weave}.
We study how recurrence changes which problems benefit from OPD
and how each pass uses the shared update.

\section{\method{}: \methodfull{}}
\label{sec:method}

As Figure~\ref{fig:pipeline} shows, \method{} converts a fully
post-trained reasoning model by applying
its middle layers three times per token with shared weights. The same
layers must now process representations from their own earlier
passes. We first adapt the model to this computation on worked
solutions. We then use on-policy distillation to improve its
predictions on trajectories it generates with the adapted loop.

\subsection{Introducing Recurrence}
\label{sec:recur}

For a transformer with $L$ layers, we use the first $\lfloor L/4\rfloor$
layers as the prelude $P$ and the last $\lfloor L/4\rfloor$ as the coda
$C$. We split the remaining layers into two blocks that together form
the recurrent core. We initialize them from the starting weight
and adopt \model{}~\citep{zhao2026loopres} to let each pass read both the
prelude output and the previous pass.

For an embedding sequence $x$, let $h=P(x)$ and let $B_s$ be the two
block outputs from pass $s$. With $B_0=\varnothing$, the recurrent
computation and final readout are
\begin{align}
 B_s &= F(h,B_{s-1}; W,\phi_s), \quad s=1,2,3, \label{eq:loop}\\
 z &= C\bigl(\mathrm{Read}(h,B_2,B_3)\bigr).
 \label{eq:readout}
\end{align}
All three passes share the original core weights $W$. The residual
vectors $\phi_s$ let each pass learn how to weight its input sources.
The coda receives a learned combination of the prelude and the last
two passes, and the language modeling head predicts the next token
from $z$. With $L_{\mathrm{core}}$ layers in the core, the model
requires $L+2L_{\mathrm{core}}$ layer evaluations per token.
Appendix~\ref{app:arch} details the residual reads and decoding caches.

\subsection{SFT for Recurrent Adaptation}

Supervised fine-tuning (SFT) adapts the shared layers to process
representations from their own earlier passes. Following
\model{}~\citep{zhao2026loopres}, we condition predictions on
demonstration prefixes and minimize next-token cross-entropy at the
final output. The loss backpropagates through all three passes and
updates the model weights and the new residual vectors together.

In Section~\ref{sec:sft-depth}, we show that SFT is necessary
for the model to learn to use recurrent depth. After SFT, the
model shifts from its original single-pass mode to reasoning
across all three passes while OPD alone cannot induce this shift.

\subsection{OPD for Stronger Recurrent Reasoning}
\label{sec:dopd}

On-policy distillation (OPD) improves the adapted model using
feedback on responses it generates with all three passes active.
At a fixed student-generated prefix, let $b$ be the generating
student's next-token distribution and $T^-$ and $T^+$ be the reference
and post-trained teacher distributions. Direct On-Policy Distillation
(DOPD)~\citep{feng2026direct} uses the log-probability difference
$r(v)=\log T^+(v)-\log T^-(v)$ as the signal for token $v$.

Following Lightning Weave~\citep{wu2026weave}, we form a tilted target
on $A=K\cup\{\bot\}$, where $K$ contains the 16 highest-probability
tokens under $b$ and $\bot$ collects the remaining probability mass.
With $r(\bot)=0$ and $\alpha=2$, the target is
\begin{equation}
 q(v)=\frac{b(v)\exp(r(v)/\alpha)}
 {\sum_{u\in A}b(u)\exp(r(u)/\alpha)},\quad v\in A.
 \label{eq:target}
\end{equation}
Let $p_\theta$ be the current student's distribution over the same
17 outcomes. We fit $q$ with the per-token loss
\begin{equation}
 \ell(\theta)=
 \frac{\alpha}{2m_b}\sum_{v\in A} b(v)
 \bigl(\log p_\theta(v)-\log q(v)\bigr)^2,
 \label{eq:loss}
\end{equation}
where $m_b=\sum_{v\in K}b(v)$. We apply the loss at the final output
and keep the prefixes and targets fixed within each 200-update OPD
block. The updated student generates fresh trajectories for the next
block (Appendix~\ref{app:opd}).

Section~\ref{sec:difficulty} shows that after SFT, looped models
gain more from OPD on hard problems than their non-recurrent
counterparts. In Section~\ref{sec:passes}, we find that the same
OPD update yields little benefit in the first pass but substantial
gains in both later passes, especially the second.
Our analysis suggests that the extra computation from recurrence
helps the student better absorb knowledge from the teacher, while OPD in turn strengthens reasoning in recurrent passes.

\section{Experiments}
\label{sec:exp}

\begin{table*}[!t]
\centering
\caption{\textbf{Main results across six reasoning models.}
On all 34 model--benchmark pairs, \method{} outperforms both the
starting model and the non-recurrent baseline trained with the same
SFT and OPD recipe. We report math accuracy (Avg@32), code accuracy
(Avg@4), and BFCL success rates in percent. Avg. covers the five math
and code benchmarks. Bold and underline mark the best and second-best
scores per model. Blue highlights \method{}. \textsuperscript{*}We evaluate these
models on math and code only.
\method{} outperforms all baselines on average in each evaluated task
domain, setting the performance frontier across different model architectures and scales.}
\label{tab:main}
\footnotesize
\setlength{\tabcolsep}{8.5pt}
\newcommand{\loopresdivider}{%
  \noalign{%
    \vskip 1pt
    \nointerlineskip
    \hbox to \linewidth{\cleaders\hbox{\rule{4pt}{\arrayrulewidth}\kern 4pt}\hfill}%
    \vskip 1pt
  }%
}
\newcommand{\avgstar}{\rlap{\textsuperscript{*}}}
\begin{tabularx}{\textwidth}{Xl*{7}{c}}
\toprule
\multirow{2}{*}{Model} & \multirow{2}{*}{Method}
 & \multicolumn{3}{c}{Math} & \multicolumn{2}{c}{LiveCodeBench}
 & BFCL & \multirow{2}{*}{Avg.} \\
\cmidrule(lr){3-5}\cmidrule(lr){6-7}\cmidrule(lr){8-8}
 & & AIME25 & AIME26 & HMMT25 & v5 & v6 & Multi-turn & \\
\midrule
\multirow{4}{*}{\textbf{Qwen3-1.7B}} & Original & 35.52 & 37.40 & 21.98 & 33.69 & 30.34 & 12.88 & 31.79 \\
 & + OPD & \underline{46.77} & \underline{49.79} & \underline{30.94} & \underline{43.55} & \underline{34.73} & 18.50 & \underline{41.16} \\
 & + SFT & 22.50 & 20.42 & 11.77 & 11.38 & 13.36 & 21.50 & 15.89 \\
 & + SFT + OPD & 37.40 & 36.88 & 16.98 & 35.84 & 32.44 & 30.88 & 31.91 \\
\loopresdivider
 & + SFT & 38.65 & 43.44 & 23.96 & 23.48 & 19.66 & \underline{32.50} & 29.83 \\
\rowcolor{LoopResResult}\cellcolor{white}\multirow{-2}{*}{\textbf{+\model{}}} & + SFT + OPD & \textbf{50.63} & \textbf{60.10} & \textbf{32.29} & \textbf{50.36} & \textbf{41.79} & \textbf{38.63} & \textbf{47.03} \\
\midrule
\multirow{4}{*}{\textbf{Qwen3-4B}} & Original & 64.69 & 65.21 & 45.52 & 54.30 & 47.33 & 32.88 & 55.41 \\
 & + OPD & \underline{75.73} & 75.31 & 51.35 & 61.20 & 52.86 & 39.25 & 63.29 \\
 & + SFT & 57.60 & 61.98 & 40.21 & 43.28 & 39.69 & 38.00 & 48.55 \\
 & + SFT + OPD & 67.50 & 75.00 & \underline{54.69} & \underline{65.86} & \underline{56.87} & \underline{44.25} & \underline{63.98} \\
\loopresdivider
 & + SFT & 71.77 & \underline{75.73} & 54.17 & 51.08 & 42.56 & 43.00 & 59.06 \\
\rowcolor{LoopResResult}\cellcolor{white}\multirow{-2}{*}{\textbf{+\model{}}} & + SFT + OPD & \textbf{76.35} & \textbf{82.71} & \textbf{62.81} & \textbf{68.19} & \textbf{60.11} & \textbf{46.38} & \textbf{70.04} \\
\midrule
\multirow{4}{*}{\textbf{Qwen3-8B}} & Original & 68.65 & 68.44 & 43.85 & 56.81 & 48.85 & 41.50 & 57.32 \\
 & + OPD & 77.60 & 75.42 & 56.15 & 64.78 & 55.73 & 47.13 & 65.94 \\
 & + SFT & 66.77 & 69.58 & 47.50 & 55.56 & 44.85 & 46.25 & 56.85 \\
 & + SFT + OPD & 77.60 & \underline{80.52} & 59.90 & \underline{71.86} & \underline{61.83} & \underline{50.63} & \underline{70.34} \\
\loopresdivider
 & + SFT & \underline{77.71} & 79.38 & \underline{61.88} & 63.35 & 52.86 & 47.00 & 67.03 \\
\rowcolor{LoopResResult}\cellcolor{white}\multirow{-2}{*}{\textbf{+\model{}}} & + SFT + OPD & \textbf{83.96} & \textbf{86.35} & \textbf{69.69} & \textbf{75.54} & \textbf{67.18} & \textbf{51.88} & \textbf{76.54} \\
\midrule
\multirow{4}{*}{\textbf{Qwen3-30B-A3B}} & Original & 73.02 & 71.98 & 53.33 & 61.56 & 55.73 & 32.63 & 63.12 \\
 & + OPD & 80.83 & 82.81 & 61.67 & 66.85 & 58.40 & 40.13 & 70.11 \\
 & + SFT & 76.35 & 80.73 & 61.88 & 64.52 & 56.49 & 45.63 & 67.99 \\
 & + SFT + OPD & \underline{83.02} & 84.79 & 68.23 & \underline{75.09} & \underline{67.75} & \underline{49.63} & \underline{75.78} \\
\loopresdivider
 & + SFT & 82.40 & \underline{85.31} & \underline{69.90} & 67.47 & 62.21 & 47.88 & 73.46 \\
\rowcolor{LoopResResult}\cellcolor{white}\multirow{-2}{*}{\textbf{+\model{}}} & + SFT + OPD & \textbf{87.29} & \textbf{90.21} & \textbf{77.50} & \textbf{78.05} & \textbf{72.33} & \textbf{51.38} & \textbf{81.07} \\
\midrule
\multirow{4}{*}{\shortstack[l]{\textbf{OLMo-3-7B-}\\\textbf{Think}}} & Original & 68.02 & 72.50 & 45.00 & 55.02 & 49.24 & \textemdash & 57.96\avgstar \\
 & + OPD & \underline{75.83} & \underline{73.44} & \underline{52.92} & 51.16 & 43.70 & \textemdash & 59.41\avgstar \\
 & + SFT & 57.19 & 62.50 & 44.48 & 44.89 & 41.22 & \textemdash & 50.06\avgstar \\
 & + SFT + OPD & 68.33 & 69.90 & 50.83 & \underline{58.06} & \underline{53.63} & \textemdash & \underline{60.15}\avgstar \\
\loopresdivider
 & + SFT & 70.63 & 70.00 & 52.60 & 52.96 & 43.51 & \textemdash & 57.94\avgstar \\
\rowcolor{LoopResResult}\cellcolor{white}\multirow{-2}{*}{\textbf{+\model{}}} & + SFT + OPD & \textbf{77.81} & \textbf{75.63} & \textbf{56.15} & \textbf{66.49} & \textbf{61.26} & \textemdash & \textbf{67.47}\avgstar \\
\midrule
\multirow{4}{*}{\shortstack[l]{\textbf{Ministral-3-8B-}\\\textbf{Reasoning}}} & Original & \underline{78.85} & \underline{82.40} & 59.38 & 27.87 & 29.58 & \textemdash & 55.61\avgstar \\
 & + OPD & 75.94 & 80.31 & 61.56 & 38.71 & 35.31 & \textemdash & 58.37\avgstar \\
 & + SFT & 67.19 & 70.63 & 49.69 & 51.70 & 47.52 & \textemdash & 57.34\avgstar \\
 & + SFT + OPD & 73.02 & 75.52 & 52.81 & \underline{64.25} & \underline{59.16} & \textemdash & 64.95\avgstar \\
\loopresdivider
 & + SFT & 78.44 & 81.56 & \textbf{63.33} & 61.56 & 55.15 & \textemdash & \underline{68.01}\avgstar \\
\rowcolor{LoopResResult}\cellcolor{white}\multirow{-2}{*}{\textbf{+\model{}}} & + SFT + OPD & \textbf{80.63} & \textbf{83.75} & \underline{63.02} & \textbf{70.52} & \textbf{66.41} & \textemdash & \textbf{72.87}\avgstar \\
\bottomrule
\end{tabularx}
\end{table*}

\subsection{Setup}
\label{sec:setup}

\paragraph{Models and baselines.}
We evaluate Qwen3-1.7B, 4B, 8B, and 30B-A3B~\citep{yang2025qwen3},
OLMo-3-7B-Think~\citep{olmo2026olmo3}, and
Ministral-3-8B-Reasoning~\citep{liu2026ministral3}. These six post-trained
reasoning models include dense and mixture-of-experts architectures.
For each model, we train recurrent and non-recurrent students with the same SFT
demonstrations, OPD prompts, and anchor pairs. Each student generates
its own OPD trajectories. We also evaluate the starting model and its
OPD-only variant. We denote the non-recurrent and recurrent checkpoints
by $\nr_0$ and $\lr_0$ after SFT and by $\nr_1$ and $\lr_1$ after OPD.

\paragraph{Training data.}
For SFT, we draw 70\% of the training data from
Logics-STEM~\citep{xu2026logics} for mathematical reasoning,
25\% from TESSY-Code~\citep{huang2026tessy} for code generation,
and 5\% from EnvFactory~\citep{xu2026envfactory} demonstrations
for multi-turn tool use. This yields a mixture of 96,000 training samples.
For OPD, we collect student trajectories on Skywork-OR1-RL-Data~\citep{he2025skyworkopenreasoner1}
for math, KlearReasoner-CodeSub-15K~\citep{su2025klear} for code, and
EnvFactory tasks for multi-turn function calling.

\paragraph{Training settings.}
We run 12,000 SFT updates with a global batch size of 16 and a peak
learning rate of $3\times10^{-5}$. For OPD, we use a global batch size
of 64 and a constant learning rate of $10^{-6}$. We run 400 OPD updates
on math and then 200 on code. The four Qwen3 models receive another
200 OPD updates on multi-turn function calling. Because OLMo-3-7B-Think
and Ministral-3-8B-Reasoning lack support for these tasks, we skip
this OPD stage for both models.
We sample OPD rollouts at temperature 1.0 with a limit of 2,048
generated tokens per response or multi-turn episode.
Every 200 OPD updates, we refresh the cache for the next block by
generating trajectories from the updated student and rescoring them
with the anchors. Appendix~\ref{app:training} gives the optimization
and sampling settings.

\paragraph{Anchor pairs.}
For Qwen3 models, we use Qwen3-8B-Base and Klear-Reasoner-8B for
math and code, and Qwen3-30B-A3B-Base and Qwen3-30B-A3B-Thinking-2507
for function calling. For OLMo-3-7B-Think, we use Qwen3-30B-A3B-Base
and Qwen3-30B-A3B-Thinking-2507 for math and code. For
Ministral-3-8B-Reasoning, we use Ministral-3-14B-Base-2512 and
Ministral-3-14B-Reasoning-2512 for math and code.

\paragraph{Benchmarks and metrics.}
For competition math, we use AIME 2025 and 2026~\citep{maa2026aime}
and the February 2025 HMMT~\citep{hmmt2025february}, averaging accuracy
over 32 responses per problem. For code generation, we use
LiveCodeBench v5 and v6~\citep{jain2025livecodebench}, averaging
accuracy over four programs per problem. For tool use, we report the
success rate over 800 BFCL v3 multi-turn
conversations~\citep{pmlr-v267-patil25a}. We set the maximum generation
length to 81,920 tokens for all benchmark evaluations.
Appendix~\ref{app:eval} gives further details on the benchmarks and
evaluation settings.

\subsection{Results}

Table~\ref{tab:main} shows that all six converted models outperform
their starting models on every evaluated benchmark. On average,
\method{} raises accuracy by 13.4 percentage points on competition
math and 19.3 points on code generation across all six models,
and by 17.1 points on BFCL across the four Qwen3 models.
The gain in the five-benchmark average ranges from 9.51 points
for OLMo-3-7B-Think to 19.22 points for Qwen3-8B.

\paragraph{Comparison with matched non-recurrent models.}
With the same SFT and OPD recipe, recurrence improves downstream
performance for all 34 model--benchmark pairs.
The gains average 9.1 points on math and 6.3 points
on code across the six models, and 3.2 points on BFCL across the
four Qwen3 models. Notably, all six looped models achieve higher
mean math accuracy with SFT alone than their non-recurrent
counterparts do with both SFT and OPD. As our Qwen3 analysis in
Sections~\ref{sec:sft-depth} and~\ref{sec:difficulty} shows, SFT
teaches the model to use the extra passes to solve a wider range
of hard problems. OPD then helps it solve them more reliably.

\paragraph{Comparison with SFT-only looped models.}
All six looped models improve further with OPD, gaining an
average of 6.4 points on competition math and 15.1 points on
code generation. The four Qwen3 models also gain an average of
4.5 points on BFCL multi-turn tool use.
In section~\ref{sec:difficulty}, we will show that OPD expands the range of
problems that looped models can solve, with the largest
gains on the harder ones. In Section~\ref{sec:passes}, we trace
these gains primarily to the recurrent passes.

\begin{figure*}[t]
\centering
\includegraphics[width=\textwidth]{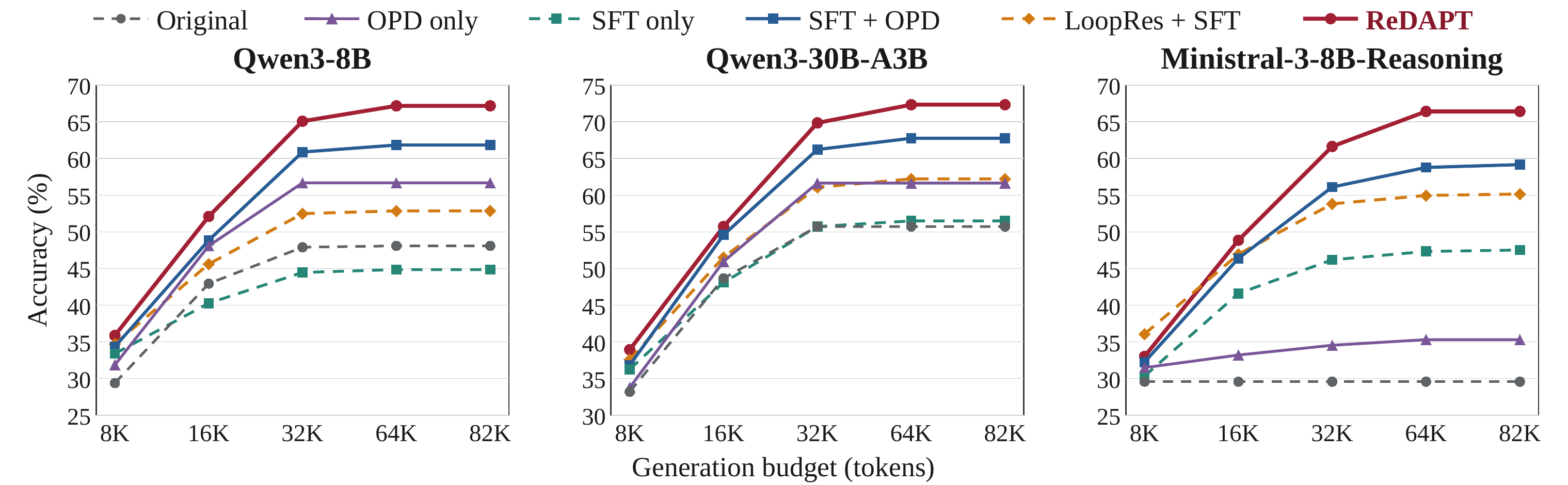}
\caption{\textbf{Performance on LiveCodeBench v6 across generation budgets.}
We compare \method{} with five baselines at budgets from 8K to 82K tokens.
\method{} leads on all three models at 32K and above. From 32K to 64K,
its lead over the strongest baseline widens on each model, rising from
4.45 to 5.85 percentage points on average.}
\label{fig:context}
\end{figure*}

\paragraph{Performance across generation budgets.}
We also compare \method{} with five baselines at generation
budgets ranging from 8K to 82K tokens. Figure~\ref{fig:context}
shows the results on LiveCodeBench v6 for Qwen3-8B,
Qwen3-30B-A3B, and Ministral-3-8B-Reasoning. At 32K tokens
and above, \method{} outperforms all five baselines. Doubling
the budget from 32K to 64K widens its lead over the strongest
baseline on all three models, from 4.45 to 5.85 points on
average. During SFT, \method{} may help models better capture
the reasoning patterns in long chains of thought distilled
from teachers, making longer generations more effective.

\begin{table*}[!t]
\centering
\caption{\textbf{Performance of Qwen3-8B across recurrent depths.}
We train separate models with SFT and OPD at each depth. Average accuracy peaks at 76.54\% with three passes. A fourth pass improves code scores but lowers scores on other tasks.}
\label{tab:recurrent-depth}
\footnotesize
\setlength{\tabcolsep}{3pt}
\begin{tabularx}{\textwidth}{l*{7}{Y}}
\toprule
\multirow{2}{*}{Variant} & \multicolumn{3}{c}{Math}
& \multicolumn{2}{c}{LiveCodeBench} & BFCL & \multirow{2}{*}{Avg.} \\
\cmidrule(lr){2-4}\cmidrule(lr){5-6}\cmidrule(lr){7-7}
& AIME25 & AIME26 & HMMT25 & v5 & v6 & Multi-turn & \\
\midrule
\rowcolor{black!8}
Original & 68.65 & 68.44 & 43.85 & 56.81 & 48.85 & 41.50 & 57.32 \\
Non-recurrent & 77.60 & 80.52 & 59.90 & 71.86 & 61.83 & 50.63 & 70.34 \\
\midrule
2 passes & 81.98 & 85.31 & 66.67 & 75.09 & 69.27 & 50.75 & 75.66 \\
\rowcolor{LoopResResult}
3 passes & \textbf{83.96} & \textbf{86.35} & \textbf{69.69}
& 75.54 & 67.18 & \textbf{51.88} & \textbf{76.54} \\
4 passes & 81.04 & 84.58 & 66.67 & \textbf{76.52} & \textbf{69.66} & 51.50 & 75.69 \\
\bottomrule
\end{tabularx}
\end{table*}

\paragraph{Performance across recurrent depths.}
When adapting a base model to a looped architecture,
\citet{zhao2026loopres} find that performance begins to
plateau after several passes.
We observe a similar limit at a shallower depth with \method{}. As Table~\ref{tab:recurrent-depth}
shows, average accuracy for Qwen3-8B peaks at 76.54\% with
three passes. With a fourth pass, performance declines on
some downstream tasks. We therefore use three passes as
our default setting.

\section{Analysis}
\label{sec:analysis}

We analyze how \method{} turns extra computation per token into
better reasoning. We ask how SFT helps the model use extra passes,
whether recurrence unlocks more of OPD's potential, and how OPD
interacts with each pass. Appendix~\ref{app:theory} analyzes how
each pass affects the output.

\paragraph{Experimental setup.}
We study the four Qwen3 models in Table~\ref{tab:main}. At each
scale, we initialize the non-recurrent and looped models from the
same checkpoint and use the same post-training settings. We
compare the two models after SFT, $\nr_0$ and $\lr_0$, and after
OPD, $\nr_1$ and $\lr_1$. For competition math and code generation,
we follow the evaluation protocol in Section~\ref{sec:setup}.

\subsection{SFT Teaches the Model to Use Recurrent Depth}
\label{sec:sft-depth}

\begin{table}[!t]
\centering
\caption{\textbf{Effect of SFT on recurrent adaptation.}
We report mean accuracy (\%) across AIME25, AIME26, and HMMT25.
\textbf{(a)} Both looped models collapse with OPD alone but
perform best with SFT followed by OPD.
\textbf{(b)} With OPD alone, neither model adapts to recurrence,
and each extra pass lowers accuracy. SFT shifts both models
from favoring one pass to relying on all three.
\textbf{(c)} Performance of Qwen3-8B across SFT steps. Accuracy rises from 3,000 to 12,000
steps as both variants learn the reasoning patterns in the data
and the looped model adapts to recurrence. OPD further boosts the performance of every SFT model.}
\label{tab:depth}
\small
\setlength{\tabcolsep}{3pt}
\renewcommand{\arraystretch}{1.08}
\begin{tabularx}{\columnwidth}{lYYYY}
\toprule
\multicolumn{5}{l}{\textit{(a) Post-training with and without recurrence}} \\
\addlinespace[1pt]
\multirow{2}{*}{Method} & \multicolumn{2}{c}{Qwen3-4B} &
\multicolumn{2}{c}{Qwen3-8B} \\
\cmidrule(lr){2-3}\cmidrule(lr){4-5}
& Non-rec. & Looped & Non-rec. & Looped \\
\midrule
\rowcolor{black!8}
Original & 58.47 & -- & 60.31 & -- \\
OPD only & 67.47 & 0.07 & 69.72 & 1.46 \\
SFT only & 53.26 & 67.22 & 61.28 & 72.99 \\
SFT + OPD & 65.73 & \cellcolor{LoopResResult}\textbf{73.96} & 72.67 & \cellcolor{LoopResResult}\textbf{80.00} \\
\end{tabularx}\par
\setlength{\tabcolsep}{1.5pt}
\begin{tabularx}{\columnwidth}{@{\hskip 3pt}l*{6}{Y}}
\midrule
\multicolumn{7}{l}{\textit{(b) Effect of extra passes at inference}} \\
\addlinespace[1pt]
\multirow{2}{*}{Method} & \multicolumn{3}{c}{Qwen3-4B} &
\multicolumn{3}{c}{Qwen3-8B} \\
\cmidrule(lr){2-4}\cmidrule(lr){5-7}
& 1 pass & 2 passes & 3 passes & 1 pass & 2 passes & 3 passes \\
\midrule
OPD only & \textbf{36.49} & 7.92 & 0.07 & \textbf{49.34} & 35.14 & 1.46 \\
SFT only & 0.17 & 3.75 & \textbf{67.22} & 0.07 & 4.10 & \textbf{72.99} \\
\end{tabularx}\par
\setlength{\tabcolsep}{3pt}
\begin{tabularx}{\columnwidth}{lYYYY}
\midrule
\multicolumn{5}{l}{\textit{(c) Effect of SFT duration on Qwen3-8B}} \\
\addlinespace[1pt]
\multirow{2}{*}{SFT steps} & \multicolumn{2}{c}{Before OPD} &
\multicolumn{2}{c}{After OPD} \\
\cmidrule(lr){2-3}\cmidrule(lr){4-5}
& Non-rec. & Looped & Non-rec. & Looped \\
\midrule
0      & 60.31 & 0.00 & 69.72 & 1.46 \\
3,000  & 43.30 & 58.65 & 57.01 & 62.01 \\
6,000  & 49.03 & 63.37 & 65.94 & 72.33 \\
12,000 & 61.28 & 72.99 & 72.67 & \cellcolor{LoopResResult}\textbf{80.00} \\
\bottomrule
\end{tabularx}
\end{table}

\paragraph{OPD alone fails after conversion.}
Table~\ref{tab:depth} reports average accuracy across the three
competition math benchmarks AIME25, AIME26, and HMMT25.
On the original Qwen3-4B and Qwen3-8B, OPD alone yields
67.47\% and 69.72\% accuracy, respectively.
As Table~\ref{tab:depth}(a) shows, applying the same recipe
immediately after converting these models to a looped architecture
yields just 0.07\% and 1.46\% accuracy.
With SFT before OPD, the looped models
surpass their non-recurrent counterparts at both scales,
reaching 73.96\% at 4B and 80.00\% at 8B. These results suggest
that OPD alone cannot adapt these models to recurrence and
that SFT is necessary before OPD.

\paragraph{SFT shifts the model from single-pass to recurrent reasoning.}
As Table~\ref{tab:depth}(b) shows, both models perform best
with a single pass after OPD alone, even though they were
trained with three. Each additional pass lowers accuracy.
After SFT, both models rely on all three passes to reason.
Their accuracy collapses when we stop after one or two.
SFT is thus key to teaching models to use recurrent depth.

\paragraph{Ablation on SFT steps.}
Table~\ref{tab:depth}(c) shows that both variants initially
underperform the original Qwen3-8B, consistent with the early
drop in accuracy observed by \citet{pmlr-v306-shen26i}.
This is because the models have not yet fully adapted to the
SFT data. As SFT progresses, the models gradually learn to
follow teachers' reasoning patterns, and the advantage
of recurrence becomes clear. After 12,000 SFT steps, the
looped model achieves 72.99\% accuracy compared with 61.28\%
for its non-recurrent counterpart. OPD further boosts the performance of every SFT checkpoint.

\begin{table}[t]
\centering
\caption{\textbf{Activation magnitude by pass in Qwen3-8B.}
We measure $A_s$ relative to the prelude. SFT shifts peak
activation magnitude from the first pass to the third.
Subsequent OPD just preserves this pattern.}
\label{tab:adapt}
\small
\setlength{\tabcolsep}{2.5pt}
\renewcommand{\arraystretch}{1.08}
\begin{tabularx}{\columnwidth}{lcYYYY}
\toprule
Method & SFT steps & $A_1$ & $A_2$ & $A_3$ & $A_3/A_1$ \\
\midrule
Initialization & 0 & \textbf{6.28} & 4.39 & 4.65 & 0.74 \\
OPD only & 0 & \textbf{6.27} & 4.73 & 4.90 & 0.78 \\
\midrule
SFT only & 6,000 & 5.32 & 5.33 & \textbf{6.05} & 1.14 \\
SFT + OPD & 6,000 & 5.38 & 5.30 & \textbf{5.93} & 1.10 \\
\midrule
SFT only & 12,000 & 5.12 & 5.06 & \textbf{5.79} & 1.13 \\
\rowcolor{LoopResResult}
SFT + OPD & 12,000 & 5.15 & 5.05 & \textbf{5.70} & 1.11 \\
\bottomrule
\end{tabularx}
\end{table}

\paragraph{SFT strengthens activations in the later passes.}
We compare the three passes of Qwen3-8B on the fixed response
prefixes described in Appendix~\ref{sec:adapt}. As
Table~\ref{tab:adapt} shows, the first
pass has the largest mean activation magnitude at initialization
and after OPD alone. By 6,000 SFT steps, the third pass has
the largest magnitude on every problem we examine. OPD preserves
this pattern at both SFT checkpoints. This reversal mirrors
the change in reasoning behavior in Table~\ref{tab:depth}(b).
SFT teaches the model to use recurrent depth, and OPD builds
on that adaptation.

\begin{table}[!t]
\centering
\caption{\textbf{OPD gains and pass@32 on competition math.}
At every scale, hard problems account for a larger share of
OPD gains in looped models than in non-recurrent models.
Looped models also solve a wider range of problems, as
measured by pass@32.}
\label{tab:gain}
\small
\setlength{\tabcolsep}{2pt}
\renewcommand{\arraystretch}{1.08}
\begin{tabularx}{\columnwidth}{lc*{5}{Y}}
\toprule
\multirow{2}{*}{Qwen3} & \multirow{2}{*}{Loop}
& \multicolumn{3}{c}{Accuracy gain}
& \multicolumn{2}{c}{pass@32} \\
\cmidrule(lr){3-5}\cmidrule(lr){6-7}
& & Hard & Other & All & SFT & + OPD \\
\midrule
\multirow{2}{*}{1.7B}
 & -- & $+0.84$ & $+16.80$ & $+12.19$ & 50.00 & 58.89 \\
 & $\checkmark$ & \cellcolor{LoopResResult}$\mathbf{+3.13}$ & $+16.06$ & $+12.33$ & 72.22 & 83.33 \\
\midrule
\multirow{2}{*}{4B}
 & -- & $+9.13$ & $+13.82$ & $+12.47$ & 81.11 & 84.44 \\
 & $\checkmark$ & \cellcolor{LoopResResult}$\mathbf{+12.02}$ & $+4.59$ & $+6.74$ & 86.67 & 90.00 \\
\midrule
\multirow{2}{*}{8B}
 & -- & $+12.02$ & $+11.13$ & $+11.39$ & 86.67 & 87.78 \\
 & $\checkmark$ & \cellcolor{LoopResResult}$\mathbf{+12.74}$ & $+4.69$ & $+7.01$ & 91.11 & 91.11 \\
\midrule
\multirow{2}{*}{30B-A3B}
 & -- & $+7.81$ & $+4.83$ & $+5.69$ & 90.00 & 90.00 \\
 & $\checkmark$ & \cellcolor{LoopResResult}$\mathbf{+14.54}$ & $+2.25$ & $+5.80$ & 94.44 & 95.56 \\
\bottomrule
\end{tabularx}
\end{table}

\subsection{Recurrence Shifts OPD Gains toward Harder Problems}
\label{sec:difficulty}

To understand where looped models gain the most from OPD, we
group the 90 competition math problems by difficulty.
We use the same measure of difficulty for all models. For
each math problem, we sample 16 responses from each of the
four starting Qwen3 models. The fraction correct across all
64 responses defines the problem's \emph{reference accuracy}.
We classify the 26 problems with reference accuracy at or
below 25\% as hard.

\begin{figure*}[!t]
\centering
\includegraphics[width=0.98\textwidth]{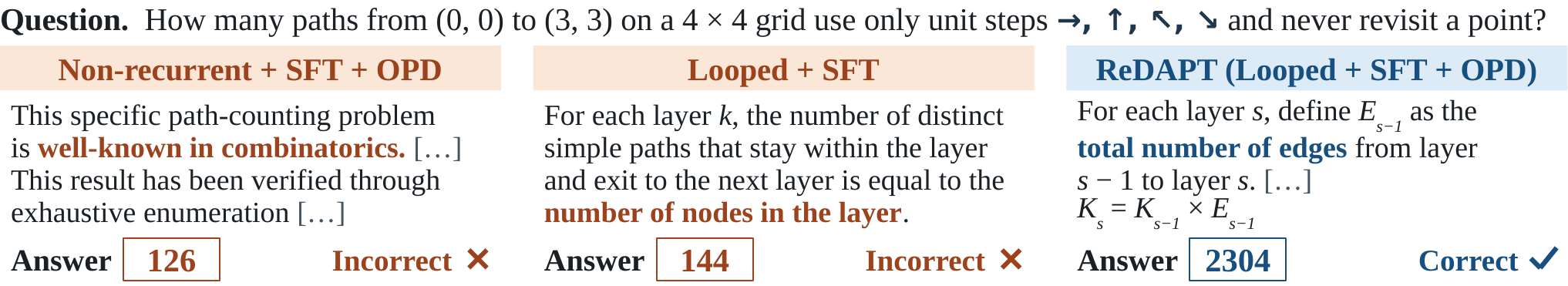}
\caption{\textbf{A case study from HMMT25 comparing \method{} with two baselines on Qwen3-30B-A3B.}
The model trained with \method{} shows the strongest reasoning on this
hard problem, finding the correct answer of 2,304 while both baselines fail.}
\label{fig:case}
\end{figure*}

\paragraph{Recurrence amplifies OPD gains on hard problems.}
As Table~\ref{tab:gain} shows, looped models gain more from
OPD on hard problems and less on the rest at all four scales.
At 30B-A3B, OPD adds about six points to overall math
accuracy with either architecture. Recurrence nearly doubles
the gain on hard problems from 7.81 to 14.54 points.
Figure~\ref{fig:case} gives an example from HMMT25.
On the easier problems, the looped model's accuracy is
already quite strong after SFT, leaving less room for
further gains from OPD.
These results suggest that the extra computation provided by
recurrence helps models learn more advanced reasoning skills
through OPD. Recurrence thus unlocks more of OPD's potential.

\paragraph{Recurrence broadens the range of problems a model can solve.}
After SFT, looped models lead their non-recurrent counterparts
by 4.44 to 22.22 points in pass@32. OPD further raises pass@32
for three of the four looped models and widens their lead at
1.7B and 30B-A3B. This suggests that recurrence brings more
hard problems within reach during SFT and that OPD can further
extend such lead.

\begin{table}[t]
\centering
\caption{\textbf{Effect of the OPD update by pass in Qwen3-4B.}
Checked passes use the OPD core, and the others use the SFT
core. The prelude and coda use OPD weights.
Applying the OPD update only in the first pass barely improves
accuracy. The update in the second or third pass yields much larger gains.}
\label{tab:core}
\small
\setlength{\tabcolsep}{2pt}
\renewcommand{\arraystretch}{1.12}
\begin{tabularx}{\columnwidth}{*{3}{>{\centering\arraybackslash}p{14pt}}*{2}{>{\centering\arraybackslash}p{32pt}}>{\centering\arraybackslash}p{38pt}YY}
\toprule
\multicolumn{3}{c}{Updated pass} & \multicolumn{3}{c}{Math}
& \multicolumn{2}{c}{LiveCodeBench} \\
\cmidrule(lr){1-3}\cmidrule(lr){4-6}\cmidrule(lr){7-8}
1 & 2 & 3 & AIME25 & AIME26 & HMMT25 & v5 & v6 \\
\midrule
\rowcolor{black!8}
-- & -- & -- & 75.31 & 79.69 & 57.50 & 57.17 & 50.38 \\
\midrule
$\checkmark$ & -- & -- & 74.90 & 79.79 & 59.69 & 58.15 & 48.66 \\
-- & $\checkmark$ & -- & \textbf{79.06} & \textbf{83.65} & \textbf{63.23} & 64.61 & \textbf{60.50} \\
-- & -- & $\checkmark$ & 76.67 & \textbf{83.65} & 61.04 & \textbf{65.41} & 56.87 \\
\midrule
\rowcolor{LoopResResult}
$\checkmark$ & $\checkmark$ & $\checkmark$ & 76.35 & 82.71 & 62.81 & 68.19 & 60.11 \\
\bottomrule
\end{tabularx}
\end{table}

\subsection{Later Passes Benefit More from OPD}
\label{sec:passes}

The three passes share the same core weights, but only the second
and third can build on an earlier pass. To test where the OPD
update helps most, we run all three passes of Qwen3-4B and
vary which passes use the updated core weights $W_1$ in place
of the SFT weights $W_0$ at inference. All other parameters
retain their post-OPD values.

\looseness=-1
\paragraph{The OPD update matters most in the recurrent passes.}
As Table~\ref{tab:core} shows, applying the OPD update only
in the first pass barely improves downstream performance. In contrast, the
same update yields substantial gains on both tasks in either later
pass, with the largest gains in the second pass.
We hypothesize this is because the first pass lays out a basic reasoning
strategy, while success on hard problems depends more on how
the recurrent passes refine it. This would explain why the OPD
training has little effect in the first pass alone but improves
substantially in later passes.

\begin{table}[t]
\centering
\caption{\textbf{Next-token agreement with the post-trained teacher.}
When the two anchors disagree, OPD increases student--teacher
agreement more in the second and third passes than in the first.
At both scales, most of this gain is already visible by the
second pass.}
\label{tab:pass-agreement}
\small
\setlength{\tabcolsep}{1.5pt}
\renewcommand{\arraystretch}{1.16}
\begin{tabular*}{\columnwidth}{@{\extracolsep{\fill}}lc*{6}{c}@{}}
\toprule
\multirow{2}{*}{Anchors} & \multirow{2}{*}{Pass}
& \multicolumn{3}{c}{Qwen3-4B} & \multicolumn{3}{c}{Qwen3-8B} \\
\cmidrule(lr){3-5}\cmidrule(l){6-8}
& & SFT & + OPD & $\Delta$ & SFT & + OPD & $\Delta$ \\
\midrule
\multirow{3}{*}{Disagree}
 & 1 & 28.83 & 33.77 & \cellcolor{LoopResResult}$+4.93$  & 28.01 & 32.90 & \cellcolor{LoopResResult}$+4.89$ \\
 & 2 & 37.78 & 47.60 & \cellcolor{LoopResResult}$+9.81$  & 37.54 & 47.96 & \cellcolor{LoopResResult}$+10.42$ \\
 & 3 & 39.00 & 50.43 & \cellcolor{LoopResResult}$+11.43$ & 39.24 & 50.36 & \cellcolor{LoopResResult}$+11.12$ \\
\midrule
\multirow{3}{*}{Agree}
 & 1 & 84.23 & 81.02 & $-3.21$ & 78.14 & 75.76 & $-2.38$ \\
 & 2 & 91.96 & 90.04 & $-1.92$ & 92.11 & 90.46 & $-1.65$ \\
 & 3 & 93.22 & 91.54 & $-1.68$ & 93.44 & 91.91 & $-1.53$ \\
\bottomrule
\end{tabular*}
\end{table}

\paragraph{Later passes better reflect the teacher's preferences.}
To trace what the student learns from OPD, we focus on positions
where post-training changed the teacher's preferred next token.
We compare the SFT and OPD checkpoints on the same partial
math solutions, measuring agreement with the post-trained
teacher after each pass. As Table~\ref{tab:pass-agreement} shows,
OPD increases agreement at these positions and slightly reduces it elsewhere.
At both scales, the gain roughly doubles from the first pass
to the second and grows only slightly in the third. By the
second pass, the student already shows most of the shift
toward the teacher's new preferences.

\section{Conclusion}
\label{sec:conclusion}

We introduced \method{}, a two-stage approach that turns fully
post-trained reasoning models into looped Transformers.
SFT teaches the model to use recurrent depth, bringing a
wider range of hard problems within reach. Recurrence shifts
the gains from OPD toward these harder problems, helping the
model solve them more reliably.
The same OPD update yields larger gains in later passes,
when the model can refine its earlier representations.
These findings show how our post-training strategy translates
the extra computation provided by recurrent depth into better
reasoning. Extensive experiments across diverse models and tasks
demonstrate consistent and substantial gains, establishing
\method{} as an effective route for converting existing reasoning
models into stronger looped models.

\paperstatements
\begingroup
\setlength{\bibsep}{12pt plus 4pt minus 1pt}
\interlinepenalty=5000
\bibliography{references}
\endgroup
\bibliographystyle{icml2027}
\newpage
\appendix
\onecolumn
\section{Theoretical Analysis of Recurrent Adaptation}
\label{app:theory}

We study two features of \model{}~\citep{zhao2026loopres}. Moving the readout forward by one
pass changes which states the coda can use. Sharing the core also lets one OPD update affect
several passes. We isolate the predictive value of the third pass and measure how much of the
decrease in OPD loss comes from each use of the shared weights.

\subsection{The Predictive Value of a Third Pass}
\label{app:theory-sft}

At a fixed checkpoint, the two-pass exit reads $(h,B_1,B_2)$ and the three-pass exit reads
$(h,B_2,B_3)$. An extra pass both adds $B_3$ and removes direct access to $B_1$.
We separate these effects with a common readout $\bar r=\mathrm{Read}(h,B_2)$.
This preserves the influence of $B_1$ on $B_2$ through the recurrent core.

\paragraph{Holding the shared sources fixed.}
For $j\in\{1,3\}$, let $\mu_j$ be the softmax average of the two blocks of $B_j$ alone,
and $\alpha_j$ their total weight when combined with $(h,B_2)$.
Each score in Equation~\ref{eq:residual} depends only on its own source and key for a fixed
output query. The shared sources therefore retain their relative weights at both exits.
Writing $r_2$ and $r_3$ for the two inputs to the coda at one position gives
\begin{equation}
 r_2=\bar r+\alpha_1(\mu_1-\bar r),\qquad
 r_3=\bar r+\alpha_3(\mu_3-\bar r).
 \label{eq:replace}
\end{equation}
At conversion, the five sources have equal weight, so $5(r_3-r_2)$ is the difference between
the two block sums whose magnitudes we measure in Table~\ref{tab:adapt}.

\paragraph{An oracle over earlier exits.}
The one-pass exit reads $(h,B_1)$, the two-pass exit reads $(h,B_1,B_2)$, and the common
readout uses $(h,B_2)$. For each $e\in\mathcal E=\{1,2,*\}$ and for exit three, we recompute the
coda on the entire prefix with that readout. Let $P_e(w)$ be the probability of a window $w$ of
$m$ reference tokens given its prefix, and let $L_e(w)=-m^{-1}\log P_e(w)$.
The oracle picks one earlier exit per window in hindsight. We fix the coda and all
readout parameters, including $q,c,g$ in Equation~\ref{eq:residual}. During three-pass
training this readout scores only $h,B_2,B_3$.

\begin{proposition}[Advantage over a mixture of earlier exits]
\label{prop:oracle}
A predictor chooses a prior $\pi\in\Delta(\mathcal E)$ over exits at the start of each window
and updates it by Bayes' rule after each token. Its loss $L_\pi$ satisfies
\begin{equation}
 \mathbb E_w[L_\pi(w)-L_3(w)]\ \geq\
 \Gamma=\mathbb E_w\!\left[\min_{e\in\mathcal E} L_e(w)-L_3(w)\right].
 \label{eq:oracle}
\end{equation}
The right side is the oracle's mean loss minus that of exit three, averaging uniformly over windows.
\end{proposition}

\begin{proof}
Set $Z_t=\sum_e\pi_e P_e(w_{1:t})$ and $Z_0=1$. Posterior weighting gives probability
$Z_t/Z_{t-1}$ to token $t$. Multiplication yields $P_\pi(w)=Z_m\leq\max_e P_e(w)$.
Taking negative logs, dividing by $m$, and averaging proves the claim. Placing all the weight
on a maximizing exit gives equality for that window.
\end{proof}

\begin{table}[!ht]
\centering
\caption{\textbf{Predictive value of the third pass in Qwen3-8B.}
The cost of dropping $B_1$ is $L_*-L_2$, and the gain from adding $B_3$ is $L_*-L_3$.
With the readout and coda fixed, the third pass beats the per-window oracle on average after SFT.
Losses are in nats per token.}
\label{tab:exit}
\small
\setlength{\tabcolsep}{4pt}
\renewcommand{\arraystretch}{1.04}
\begin{tabularx}{\linewidth}{lYccYc}
\toprule
Method & SFT steps & Cost of dropping $B_1$ & Gain from adding $B_3$ & $L_2-L_3$ & Oracle gap $\Gamma$ \\
\midrule
Initialization & 0 & $+0.817$ & $+0.145$ & $-0.672$ & $-0.757$ \\
OPD only & 0 & $+0.122$ & $-0.040$ & $-0.163$ & $-0.189$ \\
\midrule
SFT only & 6,000 & $-0.013$ & $+0.046$ & $+0.058$ & $+0.041$ \\
SFT + OPD & 6,000 & $-0.003$ & $+0.061$ & $+0.064$ & $+0.046$ \\
\midrule
SFT only & 12,000 & $-0.001$ & $+0.032$ & $+0.033$ & $+0.025$ \\
\rowcolor{LoopResResult}
SFT + OPD & 12,000 & $+0.007$ & $+0.053$ & $+0.046$ & $+0.035$ \\
\bottomrule
\end{tabularx}
\end{table}

\paragraph{SFT reduces the cost of losing direct access to pass one.}
We score nine 128-token windows per problem on the 91 Skywork problems in
Appendix~\ref{app:teacher}. At 8B, adding $B_3$ helps at conversion, yet dropping $B_1$
costs more on every problem. After 12,000 SFT steps, the largest absolute cost across problems
is 0.058 nats per token, below the smallest with OPD alone, 0.064. In Table~\ref{tab:exit},
the third pass beats the oracle by 0.025 after SFT and 0.035 after subsequent OPD.
At 4B, $\Gamma$ is $-0.457$ with OPD alone, $+0.036$ after SFT and $+0.043$ after both stages.

\clearpage
\subsection{How a Shared Update Distributes the OPD Loss Reduction}
\label{app:theory-passes}

A shared gradient step applies the sum of three gradients at every pass. We derive when
this common direction reduces the OPD loss mainly through the later passes.

\paragraph{Teacher feedback at each use of the core.}
For $N$ cached positions, let $\mathcal F(W_1',W_2',W_3')$ average Equation~\ref{eq:loss}
with a separate core copy per pass and all other parameters fixed. Evaluate at $W_s'=W$.
Write $p$ for the stacked probabilities and $a=-\nabla_p\mathcal F$.
For positive $p_x,b_x,q_x$ on the 17 outcomes $A_x=K_x\cup\{\bot\}$ at position $x$,
\begin{equation}
 a_x(v)=\frac{\alpha b_x(v)}{N m_{b_x}p_x(v)}
 \log\frac{q_x(v)}{p_x(v)} .
 \label{eq:cache-signal}
\end{equation}
For the first OPD cache, the generating SFT model gives $p=b$. Equation~\ref{eq:target} then gives
$a_x(v)=r_x(v)/(N m_{b_x})$ up to a constant in $v$, which drops out since
$\sum_v p_x(v)=1$. For a hybrid with updated non-core weights we use Equation~\ref{eq:cache-signal}.

Following \citet{kaissis2026attribution}, we unroll Equation~\ref{eq:loop}. Let $U_s$ be the partial
Jacobian of pass $s$ with respect to its core weights and $J_s$ its partial Jacobian with respect
to $B_{s-1}$ for $s\geq 2$.
Let $R_j$ differentiate $p$ through the readout and coda with respect to $B_j$, holding the
other readout inputs fixed. All states include the entire prefix. The chain rule gives the
negative gradients $g_s=-\nabla_{W_s'}\mathcal F$ and the shared direction $g$,
\begin{equation}
 w_2=(R_2^\top+J_3^\top R_3^\top)a,\qquad
 g_1=U_1^\top J_2^\top w_2,\qquad
 g_2=U_2^\top w_2,\qquad
 g_3=U_3^\top R_3^\top a,\qquad
 g=\sum_{s=1}^3 g_s .
 \label{eq:routes}
\end{equation}
Feedback reaches pass two directly and via pass three. Both signals reach pass one through
$J_2^\top$. Although the weights are shared, the inputs and residual parameters $\phi_s$ differ,
so the three $U_s$ can differ.

\paragraph{One displacement shared by all passes.}
For a change $d$ to the core, let $f(t)=\mathcal F(W+t_1d,W+t_2d,W+t_3d)$ on $[0,1]^3$.
Starting at zero, switch the three coordinates to one in any order. Let $I_s$ be the signed
loss decrease when pass $s$ switches. The total $I=\sum_s I_s=f(0)-f(\mathbf 1)$ is fixed.

\begin{theorem}[Contribution of the recurrent passes]
\label{thm:credit}
Assume $\|g_1\|\leq\tau\|g_2+g_3\|$ with $0\leq\tau<1$.
Let $G=\langle g,d\rangle>0$, $\gamma=G/(\|g\|\|d\|)$, and let $L<\infty$ be the least
Euclidean Lipschitz constant of $\nabla f$ on the cube. If $\epsilon=L/G<2/3$, then $I>0$ and
every ordering satisfies
\begin{equation}
 \frac{I_2+I_3}{I}\ \geq\
 1-\frac{\tau(\gamma^{-1}-\tau)/(1-\tau^2)+\sqrt{3}\,\epsilon}{1-3\epsilon/2}.
 \label{eq:late-share}
\end{equation}
For $g\ne0$, $d=\eta g$ and locally bounded second derivatives of $\mathcal F$, the bound approaches
$1/(1+\tau)$ as $\eta\downarrow0$.
\end{theorem}

\begin{proof}
Squaring $\|g_1\|\leq\tau\|g-g_1\|$ and completing the square gives
$\|(1-\tau^2)g_1+\tau^2g\|\leq\tau\|g\|$. Taking the inner product with $d$ yields
$\langle g_1,d\rangle\leq G\tau(\gamma^{-1}-\tau)/(1-\tau^2)$.
Since $\partial_s f(0)=-\langle g_s,d\rangle$, integrating along the diagonal yields
$|I-G|\leq L\|\mathbf 1\|^2/2=3L/2$. Every point on the edge where pass one switches
lies within $\sqrt{3}$ of zero. Integrating $-\partial_1 f$ along that edge therefore gives
$I_1\leq\langle g_1,d\rangle+\sqrt{3}L$. Dividing the upper bound by $G-3L/2$ proves
Equation~\ref{eq:late-share}. For $d=\eta g$, $\gamma=1$, $G=\eta\|g\|^2$, and bounded second
derivatives of $\mathcal F$ give $L=O(\eta^2)$, so $\epsilon\to0$.
The limiting bound is tight when $g_1=\tau(g_2+g_3)$ since then
$\langle g_1,g\rangle/\|g\|^2=\tau/(1+\tau)$.
\end{proof}

\paragraph{What weight sharing changes.}
For $d=\eta g$, Taylor expansion at zero gives $I_s=\eta\langle g_s,g\rangle+O(\eta^2)$
under the same local smoothness assumption. Subtracting cancels the cross term between
the first two passes, leaving
\[
 I_2-I_1=\eta\bigl(\|g_2\|^2-\|g_1\|^2+\langle g_2-g_1,g_3\rangle\bigr)+O(\eta^2).
\]
With separate updates $\eta g_s$ to untied copies, only the squared norms remain at first order.
Thus even with equal gradient norms, the shared update helps pass two more if its gradient
aligns more closely with the final pass.

\paragraph{When the bound is informative.}
If $\|J_2^\top w_2\|\leq\rho\|w_2\|$, $\|U_1\|_{\rm op}\leq M$,
$\|U_2^\top w_2\|\geq m\|w_2\|$ with $m>0$, and $\langle g_2,g_3\rangle\geq0$, then
$\|g_1\|\leq M\rho\|w_2\|\leq(\rho M/m)\|g_2+g_3\|$.
For $g\ne0$, $\rho M/m<1/2$ suffices for the later passes to contribute more than two thirds
for small steps along $g$. For a general displacement, put
$A=\tau(\gamma^{-1}-\tau)/(1-\tau^2)$. The bound is positive exactly when
$A+(\sqrt{3}+3/2)\epsilon<1$. Even with $\tau=0$, this requires
$\epsilon<(\sqrt{3}+3/2)^{-1}\approx0.309$.

\clearpage
\subsection{Measuring Pass Contributions on Cached OPD Trajectories}
\label{app:cache}

We sample 64 of the 12,800 trajectories uniformly without replacement from the first math
OPD cache at each scale. We score all training positions, 123,415 at 4B and 123,650 at 8B,
against their original targets.

\paragraph{All six update orders.}
Let $\mathcal L_S$ be the mean loss with the step-200 core in passes $S$ and the SFT core
elsewhere. All other parameters retain their step-200 values. We use three bits in pass order,
so $010$ updates only pass two. If $I=\mathcal L_{000}-\mathcal L_{111}>0$, the smallest
fraction of this reduction contributed by passes two and three is
\begin{equation}
 \lambda_{\min}=1-\frac{\max_{S\subseteq\{2,3\}}
 (\mathcal L_S-\mathcal L_{S\cup\{1\}})}{I}.
 \label{eq:exact-credit}
\end{equation}
Every subset $S$ can precede pass one. The later passes share the remainder.

The full update illustrates the limits of the local analysis. Let
$K=|\mathcal L_{111}-\mathcal L_{110}-\mathcal L_{101}+\mathcal L_{100}|$.
Integrating $\partial_3 f$ along two parallel unit edges one unit apart gives $K\leq L$.
Under the theorem's assumptions, $I\geq G-3L/2$, so the right side of
Equation~\ref{eq:late-share} is at most $1-\sqrt{3}K/I$, or 53.3\% at 4B and 48.3\% at 8B.
Equation~\ref{eq:exact-credit} uses the observed losses directly.

\begin{table}[!ht]
\centering
\caption{\textbf{OPD loss on cached trajectories, scaled by 1,000.}
SFT denotes the full model before OPD. All eight assignments use step-200 weights
outside the core. The last two passes account for at least 89\% of the loss reduction
from $000$ to $111$ in every order.}
\label{tab:cache}
\small
\setlength{\tabcolsep}{2pt}
\renewcommand{\arraystretch}{1.08}
\begin{tabularx}{\linewidth}{l*{9}{Y}c}
\toprule
Qwen3 & SFT & $000$ & $100$ & $010$ & $001$ & $110$ & $101$ & $011$ & $111$ & $\lambda_{\min}$ \\
\midrule
4B & 291.45 & 204.99 & 196.35 & 165.35 & 147.36 & 158.88 & 141.12 & 127.04 & 125.18 & \textbf{89.19\%} \\
8B & 286.82 & 200.06 & 192.26 & 155.15 & 141.42 & 150.12 & 135.97 & 119.07 & 118.26 & \textbf{90.47\%} \\
\bottomrule
\end{tabularx}
\end{table}

\paragraph{Later passes dominate the core update.}
We first switch all non-core parameters to their step-200 values, including the prelude, residual vectors, readout and coda.
This takes SFT to $000$ in Table~\ref{tab:cache}. Switching the core next accounts for the remaining
48.0\% and 48.5\% of the loss decrease at 4B and 8B. We measure $\lambda_{\min}$ within this
second change. On every trajectory, $I>0$ and $\lambda_{\min}$ is at least 71.28\% at 4B and
80.03\% at 8B. For any probability weights $w_i$ on trajectories, each order's share is an
average weighted by $w_i I_i$, where $I_i$ is the loss decrease on trajectory $i$.

\paragraph{Rescoring fixed predictions under a different target.}
Let $z_S=\log p_S$, $y=\log q$, and use the weighted norm from Equation~\ref{eq:loss},
\begin{equation}
 \|u\|_b^2=\frac{\alpha}{2N}\sum_x\frac{1}{m_{b_x}}
 \sum_{v\in A_x}b_x(v)u_x(v)^2,\qquad
 \mathcal L_S=\|z_S-y\|_b^2 .
 \label{eq:cache-norm}
\end{equation}
Define $v=z_{111}-z_{000}$ and $v_S=z_{S\cup\{1\}}-z_S$ for $S\subseteq\{2,3\}$.
Let $a_S=\mathcal L_S-\mathcal L_{S\cup\{1\}}$.

\begin{proposition}[Stability under changes to the target]
\label{prop:target}
Suppose $I>0$ and $\lambda_{\min}>2/3$. In the ambient space of unrestricted log-target vectors
with norm $\|\cdot\|_b$, the largest open ball around $y$ on which $I>0$ and $\lambda_{\min}>2/3$
has radius
\begin{equation}
 r_*=\min\left\{\frac{I}{2\|v\|_b},
 \ \min_{S\subseteq\{2,3\}}\frac{I/3-a_S}{2\|v/3-v_S\|_b}\right\},
 \label{eq:radius}
\end{equation}
where a zero denominator gives $+\infty$.
\end{proposition}

\begin{proof}
Replacing $y$ by $y+u$ changes $I$ by $2\langle v,u\rangle_b$ and $a_S$ by
$2\langle v_S,u\rangle_b$. The required inequalities are $I>0$ and $I/3-a_S>0$
for every $S$. Each is affine in $u$. Cauchy--Schwarz gives the distance to each
boundary in Equation~\ref{eq:radius}, attained by moving opposite its normal.
\end{proof}

At 4B and 8B, $r_*$ is 24.8\% and 26.0\% of $\|z_{000}-y\|_b$, or 20.8\% and 21.7\% of
$\|z_{\rm SFT}-y\|_b$. For normalized targets these are sufficient radii for rescoring fixed
predictions. Retraining would also change the predictions.

\clearpage
\subsection{Separating the Two Paths from the Penultimate Pass}
\label{app:paths}

For $T\geq2$, pass $T-1$ feeds both the readout and pass $T$. Let $(X_0,Y_0)$ and $(X_1,Y_1)$
denote $(B_{T-1},B_T)$ before and after restoring the SFT core only in pass $T-1$.
Recompute $r_{ab}=\mathrm{Read}(h,X_a,Y_b)$ over the prefix with softmax denominator $Z_{ab}$.
The direct, indirect and joint interventions use $r_{10},r_{01},r_{11}$, respectively. At each position,
\begin{equation}
 r_{11}-r_{00}
 =\frac{Z_{10}}{Z_{11}}(r_{10}-r_{00})+
  \frac{Z_{01}}{Z_{11}}(r_{01}-r_{00}).
 \label{eq:finite-routes}
\end{equation}
Both $Z_{ab}$ and $Z_{ab}r_{ab}$ sum separate terms for $h,X_a,Y_b$ in Equation~\ref{eq:residual}.
Substituting $S_{11}=S_{10}+S_{01}-S_{00}$ for each yields Equation~\ref{eq:finite-routes}.

\paragraph{Interaction in the OPD loss.}
On the same cache as Table~\ref{tab:cache}, let $e_{ab}=\log p_{ab}-\log q$ be the residual
after the coda and language modeling head. Define
$D=e_{10}-e_{00}$, $V=e_{01}-e_{00}$, and $H=e_{11}-e_{00}-D-V$.
Write $G_{ab}=\|e_{ab}\|_b^2-\|e_{00}\|_b^2$ for the loss increase after restoration.
Expanding the square gives the exact interaction
\begin{equation}
 G_{11}-G_{10}-G_{01}
 =\underbrace{2\langle D,V\rangle_b}_{\text{alignment of the two changes}}
  +\underbrace{\langle H,2(e_{00}+D+V)+H\rangle_b}_{\text{departure from additivity in log probabilities}} .
 \label{eq:path-interaction}
\end{equation}
In Table~\ref{tab:routes}(a), the alignment term outweighs the negative remainder.
On every one of the 64 trajectories at each scale, $\langle D,V\rangle_b$ is positive and
joint restoration raises the loss more than the two individual increases combined.

\begin{table}[!ht]
\centering
\caption{\textbf{Jointly restoring both paths raises OPD loss more than restoring each separately.}
\textbf{(a)} Loss increases and both terms in Equation~\ref{eq:path-interaction} are scaled by 1,000.
Cosine denotes $\langle D,V\rangle_b/(\|D\|_b\|V\|_b)$.
\textbf{(b)} Mean total variation distances are scaled by 100. Pass one uses the SFT core only
in the first pass. The last column reports the lower bound in Equation~\ref{eq:path-bound}.}
\label{tab:routes}
\small
\setlength{\tabcolsep}{3pt}
\renewcommand{\arraystretch}{1.02}
\begin{tabularx}{\linewidth}{lYYYYYY}
\toprule
\multicolumn{7}{l}{\textit{(a) OPD loss on cached student trajectories after 200 updates}} \\
Qwen3 & Direct $G_{10}$ & Via pass 3 $G_{01}$ & Both $G_{11}$ & Cosine & Alignment & Remainder \\
\midrule
4B & 6.83 & 4.59 & 15.94 & 0.67 & $+6.40$ & $-1.86$ \\
8B & 5.92 & 5.74 & 17.71 & 0.74 & $+8.21$ & $-2.16$ \\
\midrule
\multicolumn{7}{l}{\textit{(b) Change in next-token distributions after all OPD stages}} \\
Qwen3 & Task & Pass one & Direct & Via pass 3 & Both & Bound \\
\midrule
\multirow{2}{*}{4B} & Math & 1.21 & 2.03 & 2.21 & 3.65 & 1.26 \\
 & Code & 1.28 & 2.54 & 1.98 & 3.99 & 1.35 \\
\multirow{2}{*}{8B} & Math & 1.04 & 1.86 & 2.27 & 3.71 & 1.30 \\
 & Code & 1.14 & 2.44 & 2.07 & 4.06 & 1.47 \\
\bottomrule
\end{tabularx}
\end{table}

\paragraph{Mixing the two separate interventions.}
We repeat the intervention on the final models and the 500 problems in
Appendix~\ref{app:prefixes}. For problem $i$, let $d_i$ be full-vocabulary total variation
distance averaged over its 16 prefixes. Write $D_i,V_i,J_i$ for the distances from the
intact model $p_{00}$ to $p_{10},p_{01},p_{11}$, respectively.
Let $m_i$ mix $p_{00},p_{10},p_{01}$ with arbitrary nonnegative weights summing to one,
held fixed across the 16 prefixes of problem $i$. Then
\begin{equation}
 d_i(p_{11},m_i)\ \geq\ B_i=\max\{0,J_i-\max(D_i,V_i)\}.
 \label{eq:path-bound}
\end{equation}
Convexity gives $d_i(p_{00},m_i)\leq\max(D_i,V_i)$, so the result follows by the triangle
inequality. This bound is sharp given only the three distances. At every prefix take binary
distributions $(1-t,t)$ for $t=0,D_i,V_i,J_i$. The first three span the interval
$[0,\max(D_i,V_i)]$, whose distance to $J_i$ is $B_i$.

Any such mixture misses at least $\sum_i B_i/\sum_i J_i$ of the joint change, 34.0\% at 4B
and 35.9\% at 8B. This can arise if different paths dominate at different prefixes.
If weights can vary by prefix, convexity instead gives $d_i(p_{00},m_i)\leq D_i+V_i$ by
bounding the maximum of the two distances at each prefix by their sum. Thus even adaptive mixtures incur
error at least $\max\{0,J_i-D_i-V_i\}$, positive on 55 of 500 problems at 4B and 85 at 8B.

\paragraph{Varying depth at 8B.}
On both tasks the indirect path changes predictions more at two passes and the direct path at four.
At three, the indirect effect is larger on math and the direct effect on code.
Averaged over 90 math and 410 code problems with equal weight per problem, the direct and indirect distances
are 1.19 and 2.10, 2.34 and 2.10, and 3.26 and 1.67 at two, three and four passes
in the units of Table~\ref{tab:routes}(b).

\clearpage
\section{Implementation and Training Details}
\label{app:training}

\subsection{Recurrent Architecture}
\label{app:arch}

We preserve the starting model's weights and split its layers as shown
in Table~\ref{tab:layout}. All three passes share the core weights.
In Qwen3-30B-A3B, the router selects experts separately on each pass
using the current hidden states.

\begin{table}[ht]
\centering
\caption{\textbf{Three passes roughly double the number of layer evaluations per token.}
Each token traverses both core blocks three times and the prelude and
coda once each.}
\label{tab:layout}
\small
\begin{tabular*}{\linewidth}{@{\extracolsep{\fill}}lcccccc@{}}
\toprule
Model & Prelude & Block 1 & Block 2 & Coda & Original & Three passes \\
\midrule
Qwen3-1.7B & 7 & 7 & 7 & 7 & 28 & 56 \\
Qwen3-4B & 9 & 9 & 9 & 9 & 36 & 72 \\
Qwen3-8B & 9 & 9 & 9 & 9 & 36 & 72 \\
Qwen3-30B-A3B & 12 & 12 & 12 & 12 & 48 & 96 \\
OLMo-3-7B-Think & 8 & 8 & 8 & 8 & 32 & 64 \\
Ministral-3-8B-Reasoning & 8 & 9 & 9 & 8 & 34 & 70 \\
\bottomrule
\end{tabular*}
\end{table}

\paragraph{Residual connections.}
We use the two-block configuration of \model{}~\citep{zhao2026loopres}.
Each attention and feed-forward sublayer reads from the prelude, both
blocks of the previous pass when available, and completed blocks of
the current pass. Within a block, we sum sublayer outputs and include
this running sum as a source after the first attention sublayer.
The final sum is the block output.

\paragraph{Source weights.}
Let $x_i$ be a source vector at one token position and $k_i$ its learned
key. A structural query $q$ and a content vector $c$ determine the weight
of each source,
\begin{equation}
 e_i=k_i^\top q+
 \frac{(g\odot c)^\top x_i}
 {\sqrt{d^{-1}\lVert x_i\rVert_2^2+\epsilon}},
 \qquad
 \mathrm{Read}(\{x_i\})=\sum_i\frac{\exp(e_i)}{\sum_j\exp(e_j)}x_i .
 \label{eq:residual}
\end{equation}
Here $d$ is the hidden width and $\epsilon=10^{-6}$. Each sublayer
has separate vectors $q,c$ for each pass and shares the normalization
scale $g$ across passes. We initialize $q,c$ to zero, $g$ to one and
keys from a standard normal distribution. Each read therefore starts
as a uniform average. We compute the read in FP32 and cast its output
back to the hidden state precision.

\paragraph{Readout and decoding.}
After pass $s$, the coda receives $\mathrm{Read}(h,B_{s-1},B_s)$ with
$B_0=\varnothing$. We reuse token positions across passes and maintain
a separate key and value cache for each layer and pass during decoding.

\subsection{Supervised Fine-Tuning}
\label{app:sft}

Each epoch comprises 96,000 sequences packed to 16,384 tokens.
We draw 67,200 from Logics-STEM, 24,000 from TESSY-Code-80K and 4,800
from EnvFactory. We generate tool demonstrations with
Qwen3-30B-A3B-Thinking-2507 and keep episodes with a successful
tool execution, a final answer and a matching reference call or final
state. We compute the loss on assistant tokens. We shuffle the two
epochs with seeds 42 and 43 and train for 6,000 updates per epoch.
We train on GB300 GPUs with the settings in Table~\ref{tab:optimization}.

\begin{table}[!ht]
\centering
\caption{\textbf{Training hyperparameters for \method{}.}
Both stages use AdamW with $\epsilon=10^{-8}$ and clip the gradient norm at 1.0.}
\label{tab:optimization}
\small
\begin{tabularx}{\linewidth}{@{}lYY@{}}
\toprule
Hyperparameter & SFT & OPD \\
\midrule
Adam $\beta_1,\beta_2$ & $0.9,\ 0.95$ & $0.9,\ 0.999$ \\
Global batch size & 16 sequences & 64 trajectories \\
Learning rate & $3\times10^{-5}$ to $3\times10^{-6}$ & $10^{-6}$ \\
Schedule & 3\% warmup, cosine decay & Constant \\
Weight decay & 0.01 & 0.01 on original weight matrices \\
GPUs & 8 at 1.7B, 16 otherwise & 8 for dense models, 16 for MoE \\
\bottomrule
\end{tabularx}
\end{table}

\clearpage
\subsection{On-Policy Distillation}
\label{app:opd}

\paragraph{Prompts and trajectories.}
We sample four responses for each of 3,200 prompts per 200-update block.
We reuse the Skywork-OR1-RL-Data prompts for the second math block,
sampling fresh responses from the updated student and rescoring them
with both anchors. We then train on KlearReasoner-CodeSub-15K.
For the final Qwen3 block, we supplement 3,092 EnvFactory tasks with
108 draws from the same set. Table~\ref{tab:rounds} lists the anchor pairs.

\begin{table}[!ht]
\centering
\caption{\textbf{OPD schedule and anchor pairs.}
All six students train on math for 400 updates and code for 200 updates.
The Qwen3 students then train on multi-turn tool use for 200 updates.}
\label{tab:rounds}
\small
\setlength{\tabcolsep}{3pt}
\begin{tabular*}{\linewidth}{@{\extracolsep{\fill}}lllll@{}}
\toprule
Student family & Updates & Task & Reference $T^-$ & Post-trained teacher $T^+$ \\
\midrule
\multirow{3}{*}{Qwen3}
& 1--400 & Math & \multirow{2}{*}{Qwen3-8B-Base} & \multirow{2}{*}{Klear-Reasoner-8B} \\
& 401--600 & Code & & \\
& 601--800 & Tool use & Qwen3-30B-A3B-Base & Qwen3-30B-A3B-Thinking-2507 \\
\midrule
OLMo-3 & 1--600 & Math, code & Qwen3-30B-A3B-Base & Qwen3-30B-A3B-Thinking-2507 \\
Ministral-3 & 1--600 & Math, code & Ministral-3-14B-Base-2512 & Ministral-3-14B-Reasoning-2512 \\
\bottomrule
\end{tabular*}
\end{table}

\paragraph{Sampling and scoring.}
We sample at temperature 1.0 and top-$p=1.0$ with a budget of 2,048
generated tokens. For tool use, all assistant turns share this budget
within an 18,432-token context. At each position, we cache the student's
top 16 tokens $K$ and their probabilities. Both anchors score the same
candidates on the student's prefix. For OLMo-3-7B-Think, we match
candidates to Qwen3 tokens by their byte strings and mask positions
where any candidate lacks a single-token match.

\paragraph{Training objective.}
We aggregate the probability outside $K$ into $\bot$ for both $b$ and
$p_\theta$ and use $\alpha=2$ in Equation~\ref{eq:target}.
We apply Equation~\ref{eq:loss} to generated assistant tokens, masking
the first 48 eligible tokens of trajectories with more than 48 such
tokens. For tool use, we also mask the prediction immediately after
a closing tool-call tag. We apply no weight decay to the new residual
vectors and train the Qwen3-30B-A3B router with an auxiliary
load-balancing coefficient of $10^{-3}$.

\section{Evaluation Details}
\label{app:eval}

We use native chat templates with thinking enabled for Qwen3.
We fix the pass count throughout generation and use temperature 0.6
and top-$p=0.95$. Table~\ref{tab:main} weights the five math and code
benchmarks equally. Pooled analyses give each problem equal weight.

\paragraph{Competition math.}
AIME25, AIME26 and HMMT25 each contribute 30 problems. We sample
32 solutions per problem with top-$k=20$ and an 81,920-token context. We extend
the OLMo-3-7B-Think context from 65,536 tokens. We append
\texttt{Please reason step by step, and put your final answer within
\textbackslash boxed\{\}.} to the problem. Following \citet{zhao2026loopres},
we use Math-Verify to compare the boxed answer or final mathematical
expression with the reference. Avg@32 averages correctness over 32 samples.

\paragraph{Code generation.}
LiveCodeBench v5 and v6 contain 279 and 131 problems released from
August 1, 2024 and February 1, 2025 onward, respectively. We ask the
model to complete the starter code when provided and otherwise to read
from standard input and write to standard output. We sample four Python
programs with top-$k$ disabled and an 81,920-token output budget.
We extract the last fenced code block and run the benchmark tests with
a six-second timeout per test. Avg@4 is the fraction of programs that
pass every test, averaged across problems.

\paragraph{Generation budgets.}
For Figure~\ref{fig:context}, we truncate each LiveCodeBench v6 response
at 8,192, 16,384, 32,768, 65,536 and 81,920 tokens before extracting
the program. We rerun the tests whenever truncation changes the extracted
code. For the starting Qwen3-8B and the OPD-only Qwen3-8B and
Qwen3-30B-A3B baselines, we use fresh samples from the same checkpoints.

\paragraph{Multi-turn tool use.}
BFCL v3 contains 200 conversations in each of four settings covering
standard tasks, long contexts, missing functions and missing parameters.
We use top-$k=20$ and an 81,920-token context. We report the fraction
of the 800 conversations that pass the benchmark's multi-turn checks.

\clearpage
\begingroup
\setlength{\abovedisplayskip}{4pt plus 1pt minus 2pt}
\setlength{\belowdisplayskip}{\abovedisplayskip}
\setlength{\parskip}{4.5pt plus .5pt minus 2.5pt}
\setlength{\intextsep}{7pt plus 1pt minus 2pt}
\captionsetup[table]{skip=4pt}
\section{Supervised Adaptation across Training Steps}
\label{sec:adapt}

\subsection{Starting OPD from Intermediate Checkpoints}
\label{app:midpoint}

We extend the SFT ablation in Section~\ref{sec:sft-depth} to code
generation and multi-turn tool use. We train both Qwen3-8B students
for 800 OPD updates from each SFT checkpoint, refreshing trajectories
with the current student every 200 updates. All checkpoints follow the
same 12,000-step SFT schedule. We train the looped model with
three passes and evaluate intermediate exits by changing only the
number of passes at inference. For the 3,000-step comparison in
Table~\ref{tab:depth}, we repeat the first quarter of training with
the same initialization and data order.

\begin{table}[ht]
\centering
\caption{\textbf{Effect of SFT duration on Qwen3-8B.}
Longer SFT improves the final looped model across all three tasks.
We report accuracy in percent, the math gain from OPD in percentage points
and the gain-weighted reference accuracy $\bar p$ from Equation~\ref{eq:refgain}.
Code and tool scores use the final checkpoint.}
\label{tab:midpoint}
\small
\renewcommand{\arraystretch}{1.15}
\setlength{\tabcolsep}{3pt}
\begin{tabularx}{\linewidth}{cl*{7}{Y}}
\toprule
\multirow{2}{*}{SFT steps} & \multirow{2}{*}{Model} & \multicolumn{4}{c}{Math} & \multicolumn{2}{c}{LiveCodeBench} & BFCL \\
\cmidrule(lr){3-6}\cmidrule(lr){7-8}\cmidrule(lr){9-9}
& & SFT & Final & Gain (pp) & $\bar p$ & v5 & v6 & Multi-turn \\
\midrule
\multirow{2}{*}{6,000} & Non-recurrent & 49.03 & 65.94 & $+16.91$ & 48.36 & 67.65 & 58.40 & 50.63 \\
      & Looped & 63.37 & 72.33 & $+8.96$ & 38.92 & 69.98 & 62.60 & 50.13 \\
\midrule
\multirow{2}{*}{12,000} & Non-recurrent & 61.28 & 72.67 & $+11.39$ & 42.44 & 71.86 & 61.83 & 50.63 \\
      & Looped & 72.99 & \textbf{80.00} & $+7.01$ & 30.16 & \textbf{75.54} & \textbf{67.18} & \textbf{51.88} \\
\bottomrule
\end{tabularx}
\end{table}

\paragraph{Effect of SFT duration.}
With 6,000 SFT steps followed by OPD, the looped model reaches
72.33\% on math, close to the 72.67\% of the non-recurrent model
with 12,000 SFT steps. On the 26 hard problems, the same checkpoints
reach 32.33\% and 26.20\%, respectively. Even when their overall
accuracy is similar, the looped model solves harder problems more often.

Extending SFT from 6,000 to 12,000 steps improves the final looped
model on all three tasks in Table~\ref{tab:midpoint}. The largest
gain is on competition math, where accuracy rises by 7.67 points.
The same extension improves LiveCodeBench v5 and v6 by 5.56 and
4.58 points and BFCL by 1.75 points.

\subsection{Activation Magnitudes across Passes}

\paragraph{Shared prefixes.}
To compare passes on identical inputs, we sample one solution from each
of the starting Qwen3-1.7B, 4B and 8B models on Skywork math problems.
We retain 91 problems with three usable responses after excluding two
whose normalized prompts occur in the SFT data. We take three
128-token windows from each solution, at the beginning, middle and end.
These 819 windows also serve as the inputs for the exit comparison in
Appendix~\ref{app:theory-sft} and the teacher analysis in
Appendix~\ref{app:teacher}.

\paragraph{Measurement.}
At position $i$, the two blocks in pass $s$ produce $B_{s,1,i}$ and
$B_{s,2,i}$ before the final readout. We normalize the magnitude of
their sum by the magnitude of the prelude output $h_i$ at the same
position. We average over the same $N$ positions for all checkpoints in Table~\ref{tab:adapt},
\begin{equation}
 A_s = \frac{1}{N}\sum_{i=1}^{N}
 \frac{\lVert B_{s,1,i}+B_{s,2,i}\rVert_2}{\lVert h_i\rVert_2},
 \qquad N=104{,}832.
 \label{eq:activation}
\end{equation}

\paragraph{Effect of SFT on individual problems.}
We also compute $A_s$ separately for each problem. At 8B, the first
pass has the largest magnitude on all 91 problems at initialization
and after OPD alone. By 6,000 SFT steps, the third pass has the
largest magnitude on every problem. This ordering persists at 12,000
steps and after OPD from either checkpoint.

At 4B, adding SFT before OPD raises $A_3/A_1$ on every problem.
The ratio increases from 0.790 to 0.999 overall, with the third pass
exceeding the first on 36 problems. SFT thus strengthens later passes
at both scales, with a larger shift at 8B.

\section{Additional Results on Problem Difficulty}
\label{app:gains}

\subsection{Distribution of OPD Gains across Math Problems}

We compute reference accuracy $p_i$ from samples 17 through 32 of
each starting Qwen3 model. The 26 hard problems in
Section~\ref{sec:difficulty} include seven each from AIME25 and
AIME26 and twelve from HMMT25.

\pagebreak[3]
\begingroup
\setlength{\aboverulesep}{.3ex}
\setlength{\belowrulesep}{.45ex}
\paragraph{Difficulty of the problems that improve.}
Let $c_{i,0}$ and $c_{i,1}$ count correct answers in 32 attempts
before and after OPD. We count gains $g_i=\max(c_{i,1}-c_{i,0},0)$
and losses $\ell_i=\max(c_{i,0}-c_{i,1},0)$ separately.
We weight each reference accuracy by the number of additional correct answers,
\begin{equation}
 \bar p = \frac{\sum_i g_i p_i}{\sum_i g_i}.
 \label{eq:refgain}
\end{equation}
Lower $\bar p$ means that the gains come from problems the starting
models solve less often. In Table~\ref{tab:contrib}, recurrence lowers
$\bar p$ by 12.28 to 19.33 points across scales. The same pattern
appears after 6,000 SFT steps at 8B in Table~\ref{tab:midpoint}.

\begin{table}[ht]
\centering
\caption{\textbf{OPD helps looped models solve hard problems more consistently.}
At 8B and 30B-A3B, nearly all gains on hard problems come from those
solved at least once after SFT. Gains and losses count changes in
correct responses out of 32 per problem. $\bar p$ is the gain-weighted
reference accuracy.}
\label{tab:contrib}
\small
\setlength{\tabcolsep}{2pt}
\begin{tabularx}{\linewidth}{ll*{10}{Y}}
\toprule
\multirow{2}{*}{Qwen3} & \multirow{2}{*}{Model}
& \multicolumn{4}{c}{All 90 problems} & \multicolumn{3}{c}{26 hard problems}
& \multicolumn{3}{c}{Hard problems solved after SFT} \\
\cmidrule(lr){3-6}\cmidrule(lr){7-9}\cmidrule(lr){10-12}
& & Gains & Losses & Net & $\bar p$ (\%) & Gains & Losses & Net & Count & Gains & Net \\
\midrule
\multirow{2}{*}{1.7B} & Non-recurrent & 372 & 21 & 351 & 81.55 & 13 & 6 & 7 & 2 & 0 & $-6$ \\
 & Looped & 382 & 27 & 355 & 62.22 & 35 & 9 & 26 & 9 & 22 & 13 \\
\midrule
\multirow{2}{*}{4B} & Non-recurrent & 377 & 18 & 359 & 47.44 & 80 & 4 & 76 & 10 & 61 & 57 \\
 & Looped & 222 & 28 & 194 & 34.34 & 102 & 2 & 100 & 14 & 83 & 81 \\
\midrule
\multirow{2}{*}{8B} & Non-recurrent & 336 & 8 & 328 & 42.44 & 102 & 2 & 100 & 14 & 97 & 95 \\
 & Looped & 216 & 14 & 202 & 30.16 & 111 & 5 & 106 & 18 & 109 & 104 \\
\midrule
\multirow{2}{*}{30B-A3B} & Non-recurrent & 185 & 21 & 164 & 34.86 & 75 & 10 & 65 & 17 & 66 & 56 \\
 & Looped & 177 & 10 & 167 & 19.66 & 122 & 1 & 121 & 21 & 121 & 120 \\
\bottomrule
\end{tabularx}
\end{table}

\paragraph{From occasional to repeated success.}
After SFT, the looped 8B model solves 18 hard problems at least once.
Those problems account for 104 of the 106 net additional correct
answers after OPD. At 30B-A3B, the corresponding count is 120 of 121.
Thus, most of the improvement at both scales comes from solving
the same hard problems more consistently. The HMMT25 problem in Figure~\ref{fig:case}
alone accounts for 23 additional correct answers at 30B-A3B.
In the example, \method{} counts the outgoing edges on each diagonal
of the grid.

\subsection{Comparison with a Per-Problem Oracle}

Following \citet{li-etal-2026-llmrouterbench}, we let an oracle select
the better baseline for each problem using all 32 attempts.
On $S$ its accuracy is $100\sum_{i\in S}\max\{c^{\lr}_{i,0},c^{\nr}_{i,1}\}/(32|S|)$.

\begin{table}[!ht]
\centering
\caption{\textbf{\method{} outperforms a per-problem oracle at all four scales.}
For each math problem, the oracle chooses between the looped SFT model
$\lr_0$ and the non-recurrent SFT~+~OPD model $\nr_1$ based on which
achieves higher accuracy over 32 attempts.}
\label{tab:oracle}
\small
\setlength{\tabcolsep}{4pt}
\begin{tabularx}{\linewidth}{l*{7}{Y}}
\toprule
\multirow{2}{*}{Qwen3} & \multicolumn{4}{c}{Accuracy on all 90 problems (\%)}
 & \multicolumn{3}{c}{Margin over oracle (pp)} \\
\cmidrule(lr){2-5}\cmidrule(lr){6-8}
 & $\lr_0$ & $\nr_1$ & Oracle & \method{} & All & Hard (26) & Other (64) \\
\midrule
1.7B & 35.35 & 30.42 & 37.43 & \textbf{47.67} & $+10.24$ & $+2.04$ & $+13.57$ \\
4B & 67.22 & 65.73 & 70.52 & \textbf{73.96} & $+3.44$ & $+9.74$ & $+0.88$ \\
8B & 72.99 & 72.67 & 75.69 & \textbf{80.00} & $+4.31$ & $+11.54$ & $+1.37$ \\
30B-A3B & 79.20 & 78.68 & 81.49 & \textbf{85.00} & $+3.51$ & $+11.06$ & $+0.44$ \\
\bottomrule
\end{tabularx}
\end{table}

\method{} beats this oracle at every scale in Table~\ref{tab:oracle}.
At 8B, its lead is 11.54 points on hard problems and 1.37 on the rest.

\subsection{Results by Competition and Difficulty}

\paragraph{Individual competitions.}
We recompute $\bar p$ on each pair of competitions and evaluate the
oracle on each competition separately. In Table~\ref{tab:leaveout},
the shift toward harder problems persists for every pair.
\method{} also beats the oracle on all three competitions at each
scale. At 30B-A3B the largest margin is on HMMT25, at 5.10 points.

\begin{minipage}{\linewidth}
\captionsetup{type=table}
\centering
\caption{\textbf{The shift toward harder problems persists when we omit any one competition.}
We report $\bar p_{\nr}-\bar p_{\lr}$ on the remaining 60 problems
and the margin of \method{} over the oracle on each named competition,
both in percentage points.}
\label{tab:leaveout}
\small
\setlength{\tabcolsep}{3pt}
\begin{tabularx}{\linewidth}{l*{6}{Y}}
\toprule
\multirow{2}{*}{Qwen3} & \multicolumn{3}{c}{Omitted competition} & \multicolumn{3}{c}{Margin over oracle} \\
\cmidrule(lr){2-4}\cmidrule(lr){5-7}
 & AIME25 & AIME26 & HMMT25 & AIME25 & AIME26 & HMMT25 \\
\midrule
1.7B & 25.09 & 14.93 & 17.77 & $+7.92$ & $+15.73$ & $+7.08$ \\
4B & 14.41 & 11.87 & 12.67 & $+2.71$ & $+2.81$ & $+4.79$ \\
8B & 10.54 & 16.49 & 9.37 & $+4.48$ & $+3.44$ & $+5.00$ \\
30B-A3B & 16.83 & 17.25 & 9.79 & $+2.50$ & $+2.92$ & $+5.10$ \\
\bottomrule
\end{tabularx}
\end{minipage}\par

\endgroup
\paragraph{Difficulty thresholds.}
Table~\ref{tab:robust} reports the fraction of all gains $g_i$ that
come from problems at or below each reference accuracy threshold.
At 4B and above, hard problems account for a larger fraction of
gains with recurrence at every threshold. The difference is largest
at 30B-A3B on the 21 hardest problems, which contribute 61.02\%
of gains with recurrence and 24.86\% without it. At 1.7B, both
students obtain less than 3\% of their gains on this subset.

\begin{table}[ht]
\centering
\caption{\textbf{At 4B and above, recurrence shifts OPD gains toward harder problems at all three thresholds.}
$\nr$ and $\lr$ show the percentage of additional correct responses
on problems at or below each reference accuracy threshold.
Margin is the accuracy difference between \method{} and the oracle in
percentage points.}
\label{tab:robust}
\small
\renewcommand{\arraystretch}{1.02}
\setlength{\tabcolsep}{3pt}
\begin{tabularx}{\linewidth}{l*{9}{Y}}
\toprule
\multirow{2}{*}{Qwen3} & \multicolumn{3}{c}{$p_i\leq 12.5\%$ (21 problems)}
& \multicolumn{3}{c}{$p_i\leq 25\%$ (26 problems)}
& \multicolumn{3}{c}{$p_i\leq 50\%$ (37 problems)} \\
\cmidrule(lr){2-4}\cmidrule(lr){5-7}\cmidrule(lr){8-10}
 & $\nr$ & $\lr$ & Margin & $\nr$ & $\lr$ & Margin & $\nr$ & $\lr$ & Margin \\
\midrule
1.7B & 2.96 & 2.36 & $-1.19$ & 3.49 & 9.16 & $+2.04$ & 4.84 & 24.61 & $+6.00$ \\
4B & 5.84 & 34.23 & $+10.42$ & 21.22 & 45.95 & $+9.74$ & 50.13 & 62.61 & $+6.67$ \\
8B & 15.77 & 37.96 & $+11.16$ & 30.36 & 51.39 & $+11.54$ & 56.85 & 71.76 & $+10.22$ \\
30B-A3B & 24.86 & 61.02 & $+13.39$ & 40.54 & 68.93 & $+11.06$ & 71.35 & 86.44 & $+8.53$ \\
\bottomrule
\end{tabularx}
\end{table}

\subsection{OPD Gains on LiveCodeBench}

We group the coding problems the starting model misses in all four
attempts according to whether either SFT model passes the tests.
For each group, $I$ is the OPD gain in accuracy for the looped student
minus the gain for the non-recurrent student.

\begin{table}[ht]
\centering
\caption{\textbf{OPD helps the looped model more when both SFT models fail all four coding attempts.}
We report $I$ in percentage points, with problem counts in parentheses.
The first group contains all problems missed by the starting model.
The next two columns split this group by SFT success. Held-out $I$ uses
separate SFT attempts for grouping and scoring.}
\label{tab:codegain}
\small
\renewcommand{\arraystretch}{1.05}
\setlength{\tabcolsep}{3pt}
\begin{tabularx}{\linewidth}{cc*{4}{Y}}
\toprule
Scale & Suite & Starting model 0/4 & Both SFT 0/4 & Any SFT success & Held-out $I$ \\
\midrule
\multirow{2}{*}{4B} & v5 & $+2.48$ (101) & $+5.51$ (68) & $-3.79$ (33) & $+4.96$ \\
   & v6 & $+3.70$ (54) & $+6.88$ (40) & $-5.36$ (14) & $+3.39$ \\
\midrule
\multirow{2}{*}{8B} & v5 & $-2.21$ (102) & $+7.41$ (54) & $-13.02$ (48) & $+3.67$ \\
   & v6 & $-4.74$ (58) & $+5.15$ (34) & $-18.75$ (24) & $-0.12$ \\
\bottomrule
\end{tabularx}
\end{table}

\paragraph{Where recurrence helps.}
On problems that both SFT models miss, looped students gain 5.15
to 7.41 points more from OPD across the four comparisons in
Table~\ref{tab:codegain}. On problems that either SFT model solves,
the non-recurrent student gains more. For example, on the 24 such
problems from v6 at 8B, accuracy rises from 13.54\% to 53.13\%
without recurrence and from 41.67\% to 62.50\% with recurrence.
The non-recurrent student closes much of the gap established by SFT.

\paragraph{Separating selection and scoring.}
We also split each student's four SFT attempts into two for selection
and two for scoring. We average over all six splits per student,
weighting problems by the fraction of split pairs in which neither
student succeeds on the selection attempts. We use all four attempts
after OPD. Under this split the looped model retains a larger gain in
three comparisons, while the two gains are nearly equal at 8B on v6.

\par
\endgroup

\section{OPD Updates across Recurrent Passes}
\label{app:assign}

\subsection{All Eight Assignments of the Shared Core}

We extend Table~\ref{tab:core} to all eight assignments of the SFT
and OPD core weights in Qwen3-4B. Each digit selects the core for
one pass, with $0$ for SFT and $1$ for OPD. For example, $010$ applies
the update only on pass two. We use the final OPD weights outside
the core and keep each assignment fixed throughout generation.

\begin{table}[!t]
\centering
\caption{\textbf{Effect of the OPD update by pass in Qwen3-4B.}
Math accuracy peaks with the OPD core in pass two alone, while code
accuracy peaks with it in all three passes. Each digit selects the
SFT ($0$) or OPD ($1$) core. We report pass@4 over 410 coding problems
and count new successes among the 136 missed after SFT.}
\label{tab:allpasses}
\small
\setlength{\tabcolsep}{3pt}
\begin{tabularx}{\linewidth}{c*{7}{Y}}
\toprule
\multirow{2}{*}{Passes} & \multicolumn{3}{c}{Accuracy (\%)} & \multicolumn{2}{c}{Code coverage}
& \multicolumn{2}{c}{At limit (\%)} \\
\cmidrule(lr){2-4}\cmidrule(lr){5-6}\cmidrule(lr){7-8}
 & Hard math & All math & Code & pass@4 (\%) & Newly solved & All math & Code \\
\midrule
$000$ & 25.72 & 70.83 & 55.00 & 70.73 & 29 & 10.10 & 20.91 \\
\midrule
$100$ & 25.00 & 71.46 & 55.12 & 71.71 & 29 & 11.35 & 18.41 \\
$010$ & 32.81 & 75.31 & 63.29 & 76.59 & 46 & 7.50 & 4.45 \\
$001$ & 28.37 & 73.78 & 62.68 & 76.10 & 42 & 5.24 & 4.70 \\
\midrule
$110$ & 31.01 & 74.62 & 63.11 & 76.59 & 45 & 8.16 & 4.21 \\
$101$ & 29.45 & 73.40 & 63.96 & 75.61 & 42 & 7.60 & 2.74 \\
$011$ & 32.93 & 75.07 & 65.49 & 76.34 & 47 & 2.85 & 0.18 \\
\midrule
$111$ & 31.73 & 73.96 & 65.61 & 77.56 & 49 & 2.71 & 0.43 \\
\bottomrule
\end{tabularx}
\end{table}

\paragraph{Repeated success on hard math problems.}
On the 26 hard problems, updating only pass two raises the number of
correct responses from 214 to 273 out of 832. All 59 additional correct
responses come from the 18 problems solved at least once by $000$.
The number solved at least once falls from 18 to 16. Here the second
pass improves accuracy by making successful solutions more frequent.

\paragraph{Coverage on LiveCodeBench.}
The second pass also expands code coverage. Of the 136 problems
missed in all four attempts by the full SFT model, $000$ solves 29
at least once and $010$ solves 46. Using the OPD core on all three
passes solves 49 and gives the highest overall pass@4 in
Table~\ref{tab:allpasses}.

\begingroup
\setlength{\textfloatsep}{6pt plus 1pt minus 2pt}
\setlength{\parskip}{3pt plus .5pt minus 1.5pt}
\setlength{\abovedisplayskip}{4pt plus 1pt minus 1.5pt}
\setlength{\belowdisplayskip}{\abovedisplayskip}
\pagebreak[3]
\paragraph{Overlap across passes.}
The sum of the three individual gains over $000$ exceeds the joint
gain by 4.93 points on math and 5.49 points on code. The individual gains thus overlap.
On code, more programs also finish within the budget.
From $000$ to $111$, the fraction of responses reaching the generation
limit falls from 20.91\% to 0.43\%. Code accuracy rises by 10.61 points
overall and by 2.26 points on the 221 problems where both assignments
finish every program within the budget.

\subsection{Marginal Contribution of Each Pass}

The effect of updating one pass depends on which other passes use the
OPD weights. We average over all four assignments of the other two
passes. Writing $Y_u$ for the accuracy under assignment $u$, the
marginal contribution of pass one is
\begin{equation}
 M_1=\tfrac14\sum_{i,j\in\{0,1\}}(Y_{1ij}-Y_{0ij}).
 \label{eq:marginal}
\end{equation}
We compute $M_2$ and $M_3$ by varying the second and third digits in
the same way. In Table~\ref{tab:marginals}, pass two contributes most
on math, while passes two and three contribute about equally on code.
Both later passes contribute more than the first on~every~task.

\noindent
\begin{minipage}[t]{.485\linewidth}
\captionsetup{type=table}
\caption{\textbf{The OPD update contributes more in each later pass than in the first.}
$M_s$ averages the accuracy gain from updating pass $s$ over all four
assignments to the other passes. The last column measures the effect
of restoring the SFT core in pass one. All values are in percentage points.}
\label{tab:marginals}
\small
\renewcommand{\arraystretch}{1.15}
\setlength{\tabcolsep}{2.5pt}
\begin{tabularx}{\linewidth}{@{}cl*{3}{Y}c@{}}
\toprule
Scale & Task & $M_1$ & $M_2$ & $M_3$ & $Y_{011}{-}Y_{111}$ \\
\midrule
\noalign{\vskip 2.75pt}
\multirow{3}{*}[-10.3pt]{4B} & Hard math & $-0.66$ & $+4.99$ & $+1.98$ & $+1.20$ \\[2.75pt]
\cmidrule(l{2.5pt}){2-6}
\noalign{\vskip 2.75pt}
   & All math & $-0.39$ & $+2.37$ & $+1.00$ & $+1.11$ \\[2.75pt]
\cmidrule(l{2.5pt}){2-6}
\noalign{\vskip 2.75pt}
   & Code & $+0.34$ & $+5.18$ & $+5.30$ & $-0.12$ \\[2.75pt]
\bottomrule
\end{tabularx}
\end{minipage}%
\hfill
\begin{minipage}[t]{.485\linewidth}
\captionsetup{type=table}
\caption{\textbf{Next-token predictions change least when we remove the OPD update from pass one.}
Removing it from either later pass produces at least three times the
mean total variation distance on fixed prefixes. We scale distances by
100 and count problems where pass one has the smallest effect.}
\label{tab:passes}
\small
\renewcommand{\arraystretch}{1.15}
\setlength{\tabcolsep}{2.5pt}
\begin{tabularx}{\linewidth}{@{}cl*{3}{Y}c@{}}
\toprule
Scale & Task & First & Second & Third & Min.\ at pass 1 \\
\midrule
\multirow{2}{*}[-2.4pt]{4B} & Math & 1.21 & 3.65 & 5.15 & 88/90 \\
\cmidrule(l{2.5pt}){2-6}
   & Code & 1.28 & 3.99 & 5.02 & 408/410 \\
\midrule
\multirow{2}{*}[-2.4pt]{8B} & Math & 1.04 & 3.71 & 4.88 & 90/90 \\
\cmidrule(l{2.5pt}){2-6}
   & Code & 1.14 & 4.06 & 4.36 & 408/410 \\
\bottomrule
\end{tabularx}
\end{minipage}%

\subsection{Next-Token Predictions on Fixed Prefixes}
\label{app:prefixes}

To compare the passes at the same reasoning steps, we fix the input
prefixes across models. For each of the 90 math and 410 coding
problems, we take the first response from the non-recurrent
Qwen3-30B-A3B model after SFT and OPD. We select 16 evenly spaced
positions within the first 2,048 response tokens.

For each prefix $x$, we restore the SFT core in one pass at a time.
We measure the total variation distance from the intact model over
the full vocabulary $V$ for $u\in\{011,101,110\}$,
\begin{equation}
 d_u(x)=\tfrac12\sum_{v\in V}
 \left|p_{111}(v\mid x)-p_u(v\mid x)\right|.
 \label{eq:tv}
\end{equation}
We average over prefixes within each problem and then over problems.
Removing the update from pass one has the smallest effect on 496 of
500 problems at 4B and 498 at 8B. As Table~\ref{tab:passes} shows,
the larger effect of the later passes persists when the models see
identical prefixes.
\par
\endgroup

\clearpage
\section{Teacher Preferences across Passes}
\label{app:diagnostics}

\subsection{Agreement with the Teacher and the OPD Target}
\label{app:teacher}
\label{app:agreement}

We use the 104,832 Skywork positions described in Appendix~\ref{sec:adapt}.
After each pass, we apply the checkpoint's readout, coda and language
modeling head. We compare the most likely next token with that of
the post-trained math teacher $T^+$, averaging within each problem
before averaging over the 91 problems.

\paragraph{Where the anchors disagree.}
The reference and post-trained teachers predict different tokens at
16,877 positions. At these positions, the gain in agreement with
$T^+$ roughly doubles from pass one to pass two in
Table~\ref{tab:pass-agreement}. Across all positions, agreement with the OPD model's own final
prediction rises from 74.25\% after pass one to 91.64\% after pass two
at 4B and from 69.41\% to 91.93\% at 8B.

\paragraph{Where the tilted target changes the preferred token.}
We construct $q$ in Equation~\ref{eq:target} with the starting model
as $b$ and the math anchors in Table~\ref{tab:rounds}. We select
positions where $q$ favors a different token in $K$ from the one
preferred by $b$. Table~\ref{tab:target-agreement} shows that the gain in agreement with
$q$ more than doubles from the first pass to the second at both scales.

\begin{table}[!ht]
\centering
\caption{\textbf{Agreement with the tilted target across passes.}
We report the change from SFT to OPD in percentage points where the
target changes the starting model's top token. The gain more than
doubles between the first and second passes.}
\label{tab:target-agreement}
\small
\begin{tabularx}{\linewidth}{@{}lYYYY@{}}
\toprule
Model & Positions & Pass 1 & Pass 2 & Pass 3 \\
\midrule
Qwen3-4B & 7,009 & $+6.74$ & $+16.38$ & $+18.67$ \\
Qwen3-8B & 7,097 & $+6.86$ & $+15.83$ & $+18.14$ \\
\bottomrule
\end{tabularx}
\end{table}

\subsection{Changes in the Student Distribution}

We compare the SFT and final checkpoints on the same Skywork prefixes.
Table~\ref{tab:teacher} reports the full-vocabulary divergence
$D_{\mathrm{KL}}(T^+\Vert p_\theta)$, the loss in Equation~\ref{eq:loss}
and the probabilities of two tokens. One is the teacher's top choice.
The other has the largest log probability ratio $r(v)$ among the
16 candidates in $K$.

\begin{table}[!ht]
\centering
\caption{\textbf{Changes in next-token predictions on fixed math prefixes.}
The probability of the token with the largest teacher log ratio rises
more than that of the teacher's top token. We report probabilities in
percent and $\Delta$ as the value after OPD minus the SFT value.}
\label{tab:teacher}
\small
\setlength{\tabcolsep}{3pt}
\begin{tabularx}{\linewidth}{@{}ll*{6}{Y}@{}}
\toprule
\multirow{2}{*}{Qwen3} & \multirow{2}{*}{Measure}
 & \multicolumn{3}{c}{Non-recurrent} & \multicolumn{3}{c}{Looped} \\
\cmidrule(lr){3-5}\cmidrule(l){6-8}
& & SFT & + OPD & $\Delta$ & SFT & + OPD & $\Delta$ \\
\midrule
\multirow{4}{*}{4B} & Teacher KL & 0.6741 & 0.7082 & $+0.0341$ & 0.6681 & 0.7012 & $+0.0332$ \\
 & Projection loss & 1.4269 & 2.3478 & $+0.9209$ & 1.3394 & 2.4030 & $+1.0636$ \\
 & Teacher's top token & 82.73 & 83.53 & $+0.80$ & 82.74 & 83.49 & $+0.75$ \\
 & Largest log ratio & 45.19 & 47.60 & $+2.41$ & 45.22 & 47.71 & $+2.49$ \\
\midrule
\multirow{4}{*}{8B} & Teacher KL & 0.6940 & 0.7042 & $+0.0103$ & 0.6902 & 0.7198 & $+0.0296$ \\
 & Projection loss & 1.3738 & 2.1976 & $+0.8238$ & 1.4745 & 2.4279 & $+0.9534$ \\
 & Teacher's top token & 83.13 & 84.12 & $+0.99$ & 83.04 & 83.86 & $+0.82$ \\
 & Largest log ratio & 45.84 & 48.08 & $+2.23$ & 45.89 & 48.23 & $+2.34$ \\
\bottomrule
\end{tabularx}
\end{table}

At both scales, the probability gain for the largest-ratio token
is more than twice that for the teacher's top token. This distinction
reflects the target in Equation~\ref{eq:target}, which favors tokens
the teacher learned to prefer during post-training. After math, code
and tool-use OPD, both architectures place more mass on these tokens
even as KL divergence and projection loss increase on the fixed prefixes.

\paragraph{Preference for successful continuations.}
\label{app:branches}
For each final Qwen3-30B-A3B model, we pair the correct and incorrect
responses with the longest shared prefix and at least 128 tokens on
each branch after they diverge. This gives 43 math and 122 coding
problems. We measure the mean log probability of the next 128 tokens
on the correct branch minus that on the incorrect branch, averaging
over source models within each problem. After OPD, the difference
between the third and first passes on this measure grows by 0.0230
nats per token on math and 0.0092 on code at 8B. At 4B it grows by
0.0060 on math and falls by 0.0054 on code.

\clearpage
\section{Case Studies}
\label{app:cases}

We extend the comparison in Figure~\ref{fig:case} to six examples
across competition math, code generation and multi-turn tool use.
Each example compares the non-recurrent model after SFT and OPD,
the looped model after SFT, and \method{} on the same input.
Within each example we match the sampling seed across the three
methods. We condense the questions and mark omissions with $[\ldots]$.

\subsection{Competition Math}

\begin{figure}[!ht]
\centering
\includegraphics[width=\linewidth]{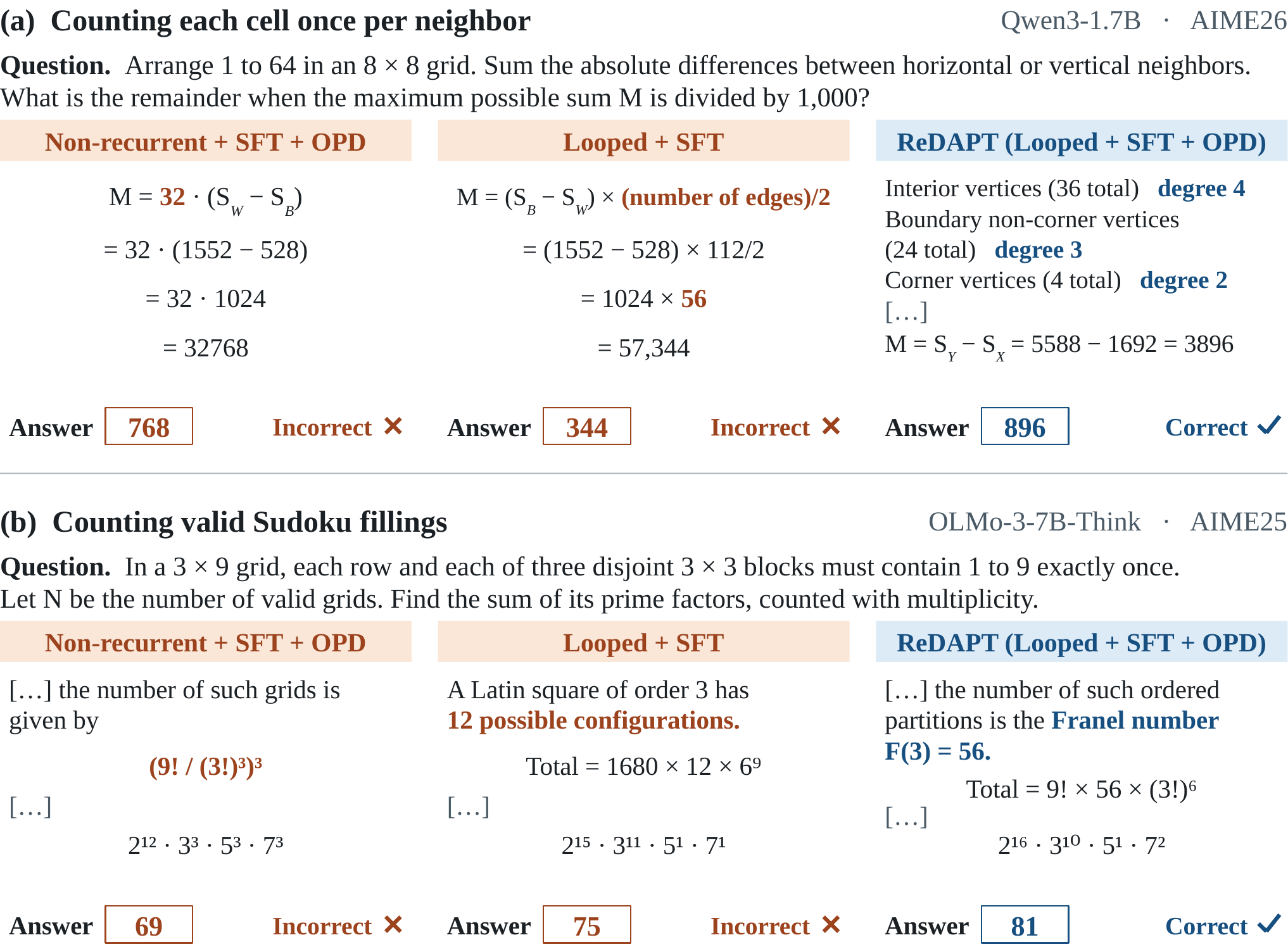}
\caption{\textbf{Competition math examples from AIME26 and AIME25.}
\textbf{(a)} \method{} weights each grid entry by its number of neighbors.
Both baselines use a single multiplier for the entire grid.
\textbf{(b)} \method{} counts the 56 legal assignments in the middle
block before arranging the digits within each row.}
\label{fig:math-cases}
\end{figure}

\paragraph{Counting neighboring pairs.}
In Figure~\ref{fig:math-cases}(a), both baselines divide the grid
into two colors and multiply the difference between the color sums
by a single factor. \method{} counts each cell once per incident edge.
Interior cells appear four times, edge cells three times and corners
twice. Assigning 1 through 32 to one color and 33 through 64 to the
other puts the larger endpoint of every edge on the same color.
Placing the extremes in the interior and the values closest to 32.5
at the corners gives $5{,}588-1{,}692=3{,}896$.

\paragraph{Counting Sudoku fillings.}
In Figure~\ref{fig:math-cases}(b), the first block admits $9!$
fillings. Each digit must change rows in the middle block.
If $k$ digits move from the first row to the second, the row sizes
force the same number to move from the second to the third and
from the third to the first. The number of choices is therefore
$\sum_{k=0}^3\binom{3}{k}^3=56$. The remaining row sets are fixed.
Permuting the digits within each row of the last two blocks gives
$9!\times56\times(3!)^6$ fillings, whose prime factors sum to 81
with multiplicity.

\clearpage
\subsection{Code Generation}

\begin{figure}[!ht]
\centering
\includegraphics[width=\linewidth]{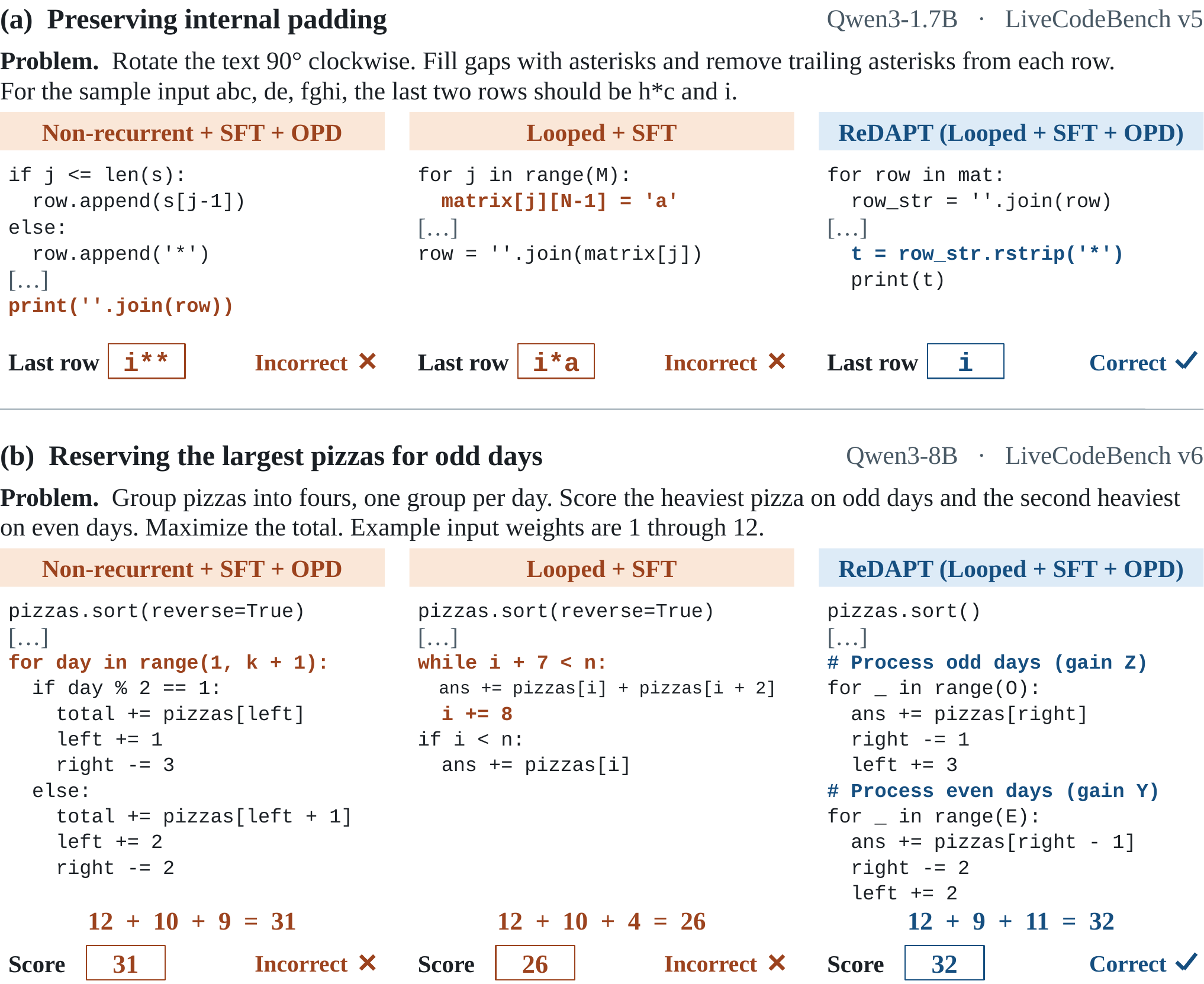}
\caption{\textbf{Generated programs on LiveCodeBench v5 and v6.}
\textbf{(a)} On the first sample from ABC366 B, only \method{}
preserves the internal asterisk in \texttt{h*c} and prints \texttt{i}
on the last line.
\textbf{(b)} On an illustrative input for \emph{Eat Pizzas}, \method{}
reserves the two largest pizzas for odd days and attains the maximum
score of 32. The verdicts refer to the full benchmark tests.}
\label{fig:code-cases}
\end{figure}

Figure~\ref{fig:code-cases} compares the generated Python programs.
The first example shows how \method{} handles two kinds of padding.
The second shows how the order of allocation changes the score in
a greedy algorithm.

\paragraph{Removing trailing padding.}
In ABC366 B, a missing character can create either a gap inside a
row or padding at its end. The non-recurrent program prints both.
The looped SFT program overwrites the last column with
\texttt{a}, including positions containing valid letters.
\method{} uses \texttt{rstrip('*')} on each output row, leaving
the interior gap in the third row intact.

\paragraph{Choosing the order of allocation.}
In \emph{Eat Pizzas}, assigning pizzas in chronological order
uses the pizza of weight 11 on day two, when only the second
heaviest pizza scores. The looped SFT program processes eight
pizzas at a time, leaving only weights 1 through 4 for day three.
\method{} first reserves 12 and 11 for days one and three.
It pairs 10 with 9 on day two, scoring 9 for a total of
$12+9+11=32$. Exhaustively enumerating the 34,650 assignments
of twelve pizzas to three labeled groups confirms this optimum.

\clearpage
\subsection{Multi-Turn Tool Use}

\begin{figure}[!ht]
\centering
\includegraphics[width=\linewidth]{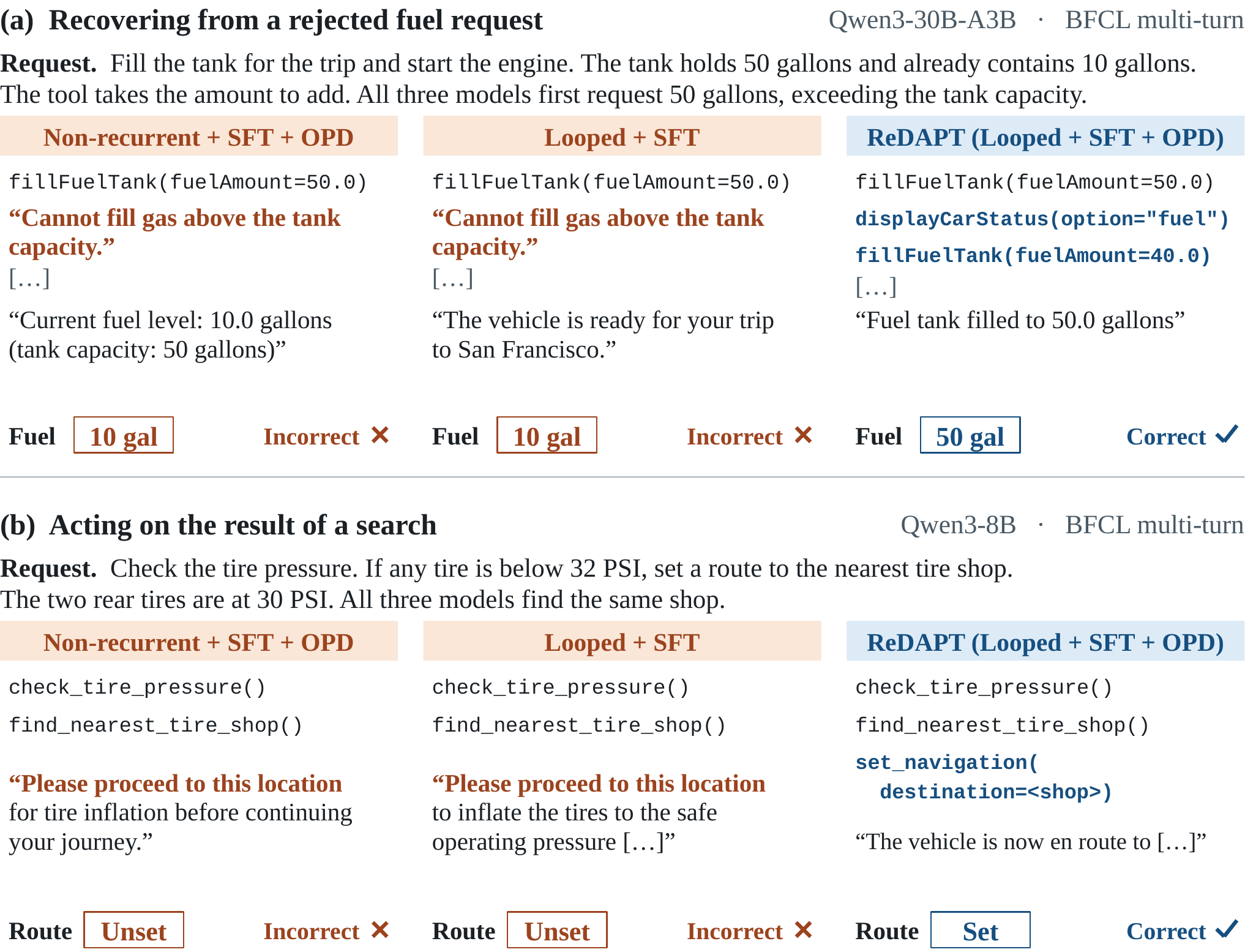}
\caption{\textbf{Multi-turn tool use on BFCL v3.}
\textbf{(a)} After a rejected call, \method{} checks the fuel level
and adds the remaining 40 gallons.
\textbf{(b)} All three models locate the nearest tire shop. Only
\method{} passes the returned location to the navigation tool.
The boxes show the final state of the simulated vehicle.}
\label{fig:tool-cases}
\end{figure}

Figure~\ref{fig:tool-cases} shows selected calls and replies from
the second turn of two BFCL conversations. We evaluate each
conversation from the same initial state with the same tools.
We write \texttt{<shop>} for the address returned by the search.

\paragraph{Correcting a tool argument.}
The first turn establishes that the vehicle needs fuel for the trip.
The user then asks the assistant to fill the tank and start the
engine. The fuel tool interprets its argument as an amount to add.
With 10 gallons already in the tank, adding 50 would exceed its
capacity. Both baselines start the engine but leave the fuel level
unchanged. \method{} checks the current level, retries with 40
gallons and completes both requests.

\paragraph{Following through on a conditional request.}
In the second conversation, a tire pressure below 32 PSI should
trigger navigation to a service center. All three models check the
pressure and locate the nearest shop after finding two tires at
30 PSI. Both baselines tell the user where to go and leave the destination
unset. \method{} calls \texttt{set\_navigation} with the location
returned by the search and completes the request.

\end{document}